%% file: main.tex
\documentclass[letterpaper,10pt,journal]{IEEEtran}
\usepackage{amsmath,amssymb}
\usepackage{algorithm}
\usepackage{capt-of}
\usepackage[noend]{algpseudocode}
\usepackage{booktabs,multirow,array,adjustbox,xcolor,graphicx,cite,tabularx}
\usepackage{placeins,needspace}
\usepackage[hidelinks]{hyperref}
\usepackage{cleveref}
\hypersetup{pdftitle={SHARP: Surgical Hybrid Asymmetric Residual Policy with Visuomotor Reinforcement Learning},
  pdfauthor={Jin Wu, Jianshu Hu, Chonlam Ho, Lei Song, Qingbiao Li, Qi Dou, Yutong Ban}}
\algrenewcommand\algorithmicrequire{\textbf{Input:}}
\algrenewcommand\algorithmicensure{\textbf{Initialize:}}
\begin{document}
\title{SHARP: Surgical Hybrid Asymmetric Residual Policy with Visuomotor Reinforcement Learning}
\author{Jin~Wu$^{1}$, Jianshu~Hu$^{2}$, Chonlam~Ho$^{3}$, Lei~Song$^{4}$,
  Qingbiao~Li$^{5}$, Qi~Dou$^{4}$, and Yutong~Ban$^{3}$%
\thanks{$^{1}$The University of Texas at Austin, Austin, TX, USA.\par
$^{2}$Shanghai Institute of Physical Intelligence and Robotics, Shanghai, China.\par
$^{3}$Shanghai Jiao Tong University, Shanghai, China.\par
$^{4}$The Chinese University of Hong Kong, Hong Kong SAR, China.\par
$^{5}$University of Macau, Macao SAR, China.}}
\maketitle
\begin{abstract}
Surgical manipulation requires precise control under partial observations and limited demonstrations. Imitation learning suffers from compounding errors, while reinforcement learning requires extensive exploration. We introduce Surgical Hybrid Asymmetric Residual Policy (SHARP), which augments a frozen imitation policy with learned closed-loop corrections. SHARP combines an asymmetric actor-critic architecture using privileged simulation information, demonstration-guided residual learning, and scheduled exploration. Across image-based surgical tasks in SurRoL, SHARP improves over non-residual policies and residual reinforcement learning baselines, achieving success rates above 90\% on general tasks and up to a twofold gain on challenging bimanual tasks. We also replay policy-inferred trajectories on a physical robot with simulation-matched initial configurations, demonstrating execution across seven surgical manipulation tasks.
\end{abstract}


\section{Introduction}
\IEEEPARstart{T}{he} rapid development of surgical robots has revolutionized Minimally Invasive Surgery, significantly reducing the physical burden on surgeons while improving patient outcomes. However, current surgical robots function primarily as teleoperation systems~\cite{kazanzidesOpensourceResearchKit2014}, relying heavily on continuous human control and expertise. Automating surgical tasks holds the potential to mitigate surgeon fatigue and enhance operational consistency.

\begin{figure*}[!t]
  \centering
  \includegraphics[width=0.95\linewidth]{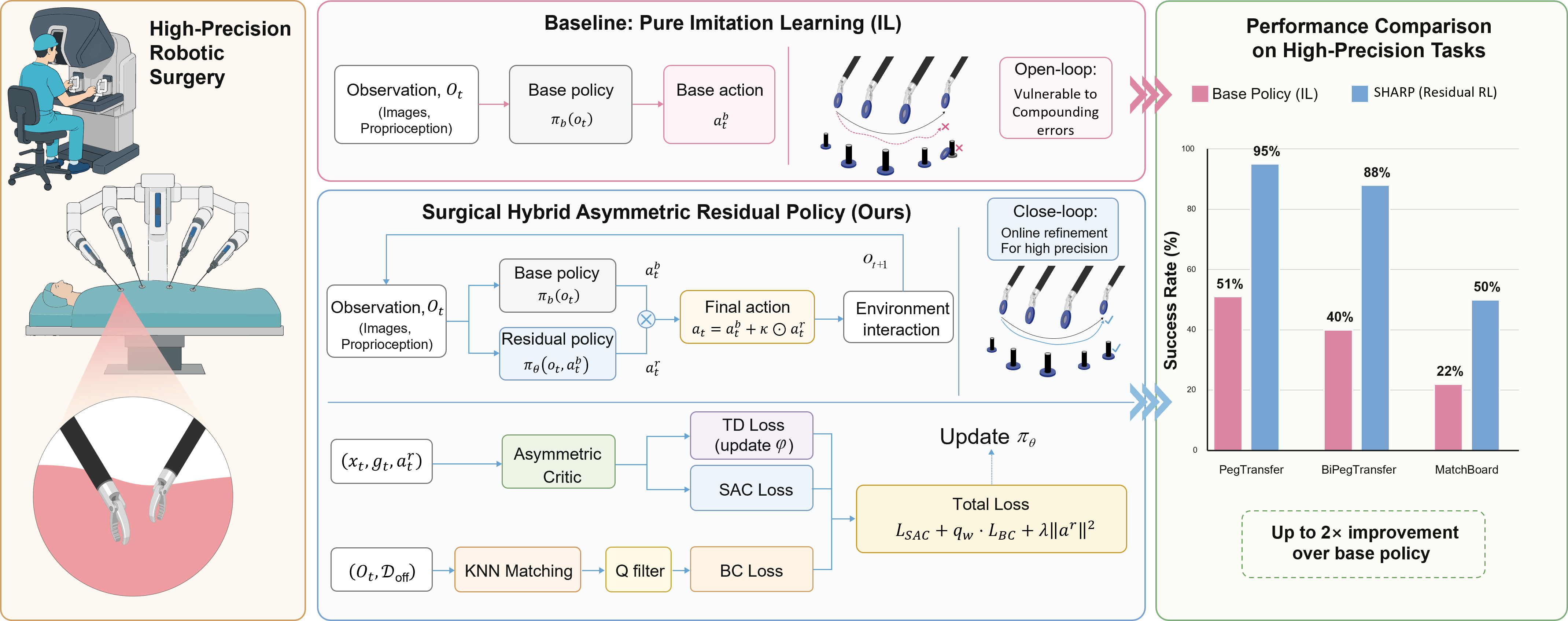}
  \caption{\textbf{Comparison between conventional open-loop imitation learning and closed-loop residual refinement introduced in our framework.}
  A base policy trained by imitation learning executes action chunks in an
  open loop \textit{(upper middle)}, where small errors accumulate and pull the
  trajectory away from the expert path. SHARP \textit{(lower middle)} wraps the
  frozen base policy with a lightweight residual policy that injects
  high-frequency, closed-loop corrections, recovering precision without
  retraining the base model. \textit{(Right)} The result is a marked gain on
  high-precision tasks, up to $2\times$ over the base policy.
  Details in Section~\ref{sec:methodology}.}
  \label{fig::teaser}
\end{figure*}

Yet, compared to general robotic manipulation, surgical automation presents unique and formidable challenges, including stringent safety standards~\cite{hu2026ssp}, complex tool-tissue interactions, and the reliance on partial observations from endoscopic vision~\cite{hsieh2026extrags}. Consequently, developing robust control policies capable of performing these tasks with

high precision remains an open challenge.

Prior research has extensively explored model-based strategies, utilizing handcrafted rules and heuristics to automate specific surgical tasks.
For instance, STITCH~\cite{hariSTITCHAugmentedDexterity2024a} achieves augmented dexterity in suturing through predefined motion primitives and failure recovery strategies.
Similarly, Marra et al.~\cite{marraMPCSuturingStitch2024} implement a Model Predictive Control (MPC) framework leveraging precise kinematic modeling. Other works have utilized geometric modeling and ellipse regression for needle pose estimation~\cite{chiuMarkerlessSutureNeedle2022,ozgunerThreeDimensionalSurgicalNeedle2018} or focused on automating specific sub-tasks such as needle picking~\cite{dettorreAutomatedPickupSuturing2018, linEndtoEndLearningDeep2023}, handover~\cite{chiuBimanualRegraspingSuture2021}, and suture placement~\cite{Automating2DSuture}. While these methods demonstrate reliability within constrained settings by using handcrafted rules, they often lack the adaptability required for diverse surgical scenarios.

Furthermore, designing such rules necessitates significant domain expertise and engineering efforts, severely limiting scalability to new tasks~\cite{huberDeepHomographyEstimation2022}.

To overcome these limitations, recent advances have shifted towards data-driven learning-based approaches. Imitation Learning (IL), in particular, has shown potential in handling complex surgical scenarios. SurgicAI \cite{wuSurgicAIHierarchicalPlatform2025} benchmarks the performance of various image representation models in downstream policy learning for surgical skills, and establishes a hierarchical planner for sub-skill integration.
SRT \cite{kimSurgicalRobotTransformer2024} employs the state-of-the-art imitation learning algorithms to learn visuomotor policies for multiple surgical tasks and shows precise maneuvers in complex skills such as knot-tying.
SRT-H \cite{kimSRTHHierarchicalFramework2025} further extends the autonomy with language conditioning, enabling long-horizon task planning and execution.
Moreover, recent work \cite{schmidgallGeneralpurposeFoundationModels2024a,haworthSutureBotPrecisionFramework2025} applies vision-language-action

(VLA) models for end-to-end suturing.
However, the success of these methods heavily depends on the scale and quality of the demonstration dataset. For example, SutureBot~\cite{haworthSutureBotPrecisionFramework2025} requires over 1,890 manually collected demonstrations, incurring prohibitive time and labor costs. More importantly, pure imitation learning does not explicitly optimize task success through interaction. Once the policy deviates from the demonstrated trajectory due to visual ambiguity, contact uncertainty, or accumulated execution error, it lacks a corrective mechanism to recover. This limitation is particularly critical in high-precision surgical manipulation, where small pose errors can lead to task failure.

Alternatively, Reinforcement Learning (RL) offers a complementary paradigm by enabling agents to learn optimal policies through trial-and-error. Supported by simulators such as SurRoL~\cite{xuSurRoLOpensourceReinforcement2021}, AMBF-RL~\cite{varierAMBFRLRealtimeSimulation2022}, Surgical Gym~\cite{schmidgallSurgicalGymHighperformance2024a}, and ORBIT-Surgical \cite{yuORBITsurgicalOpensimulationFramework2024a}, RL has proven effective in tasks such as needle handover, regrasp and insertion \cite{wuSurgicAIHierarchicalPlatform2025}, peg transfer, and gauze retrieve \cite{huangDemonstrationguidedReinforcementLearning2023, hoSurgIRLLifelongLearning2025} without requiring extensive handcrafted rules or large-scale human-collected data.
However, most existing surgical RL benchmarks rely on low-dimensional, privileged state information (e.g., exact object pose), which is rarely available in real-world clinical settings. Though some work has explored the integration of foundation models and perceptual regressors \cite{longSurgicalEmbodiedIntelligence2025} to extract visual features into low-dimensional state information for RL, these methods often require additional prompt engineering and struggle to parameterize deformable or visually ambiguous surgical objects. As a result, direct RL from image observations remains difficult to scale to high-precision surgical manipulation. In addition, the sparse rewards, long exploration horizon, and millimeter-level accuracy requirements make learning from scratch prohibitively sample-inefficient and unstable.~\cite{bellemare2016unifying}.

In this paper, we propose a robust framework designed to bridge the gap between open
loop imitation policies and closed-loop high-precision surgical manipulation as shown in Fig.~\ref{fig::teaser}.
Our approach aims to push the performance boundary of surgical visuomotor policies given limited demonstration data. We introduce a \textit{residual reinforcement learning} workflow that enhances a pre-trained imitation learning base policy. The base policy provides a stable, visually-guided initial trajectory that approximates expert behavior, significantly alleviating the exploration burden in online learning phase. Building upon this foundation, a residual policy learns closed-loop corrective actions to refine the trajectory, effectively addressing the compounding errors of IL and the exploration challenges of RL.
The key contributions of this paper are summarized as follows:

\begin{itemize}
    \item We introduce \textbf{Surgical Hybrid Asymmetric Residual Policy (SHARP)}, a surgical robotic automation framework that converts pre-trained visuomotor imitation policies into reliable closed-loop controllers for high-precision manipulation. The framework transforms open-loop action chunks into reactive closed-loop policies through three stages: base policy pretraining, offline residual data collection, and online residual learning.

    \item We design a sample-efficient residual RL algorithm that refines a frozen base policy via bounded corrective actions. It combines asymmetric actor-critic architecture, retrieval-guided residual supervision, and progressive exploration, enabling stable closed-loop correction under sparse rewards while preserving the smooth action sequences of the pre-trained imitation policy.

    \item Extensive experiments and ablation studies across diverse image-based surgical manipulation tasks show that SHARP consistently outperforms state-of-the-art baselines, achieving over 90\% success on general tasks and  2$\times$ higher success on challenging high-precision tasks compared with the current strongest policy.
\end{itemize}

\section{Related Work}
\label{sec:related_work}

\subsection{Imitation Learning: From General Manipulation to Surgical Automation}

Imitation Learning (IL) has been widely adopted in robotic manipulation due to its ability to directly learn complex behaviors from human demonstrations~\cite{wu2026dextera}. Over time, the field has evolved from deterministic regression-based frameworks such as Behavior Cloning (BC)~\cite{pomerleauALVINNAutonomousLand1988} to probabilistic and generative formulations~\cite{shafiullah2022behavior,florence2022implicit} , which are capable of modeling multi-modal action distributions and long-horizon dependencies.
Instead of merely increasing architectural complexity, this progression reflects a fundamental shift from point-wise action prediction to structured sequence modeling under uncertainty.
Recent imitation learning architectures have advanced from single-step action regression toward structured sequence modeling. ACT~\cite{zhaoLearningFinegrainedBimanual2023a} uses a CVAE-based transformer~\cite{sohnLearningStructuredOutput2015} to generate coherent action chunks for long-horizon manipulation, while Diffusion Policy~\cite{chiDiffusionPolicyVisuomotor2024} formulates action generation as conditional denoising to model multimodal behaviors. Flow-matching methods~\cite{lipmanFlowMatchingGenerative2023} further improve sampling efficiency by learning continuous velocity fields instead of iterative stochastic denoising. At a larger scale, VLA models such as $\pi_0$~\cite{black$p_0$VisionlanguageactionFlow2024}, RT-2~\cite{brohanRT2VisionLanguageActionModels2023a}, and OpenVLA~\cite{kimOpenVLAOpensourceVisionlanguageaction2024} incorporate visual and linguistic priors to support generalization across goals, objects, and environments.

Following these advancements, the surgical robotics community has increasingly adopted these architectures to handle the surgical automation. SRT~\cite{kimSurgicalRobotTransformer2024} uses ACT as its backbones to achieve high-precision visuomotor skills like knot-tying and needle regrasping. Its extension, SRT-H~\cite{kimSRTHHierarchicalFramework2025}, further introduces hierarchical planning and language conditioning, enabling the execution of long-horizon procedures such as gallbladder surgery. Likewise, SutureBot~\cite{haworthSutureBotPrecisionFramework2025} leverages a goal-conditioned VLA framework to perform end-to-end suturing. Recent work DSP~\cite{ho2025diffusion} proposed a diffusion-based framework to enable policy learning under even imperfect trajectory data. Despite the sophistication of these models, they remain fundamentally bounded by the quality and size of the training data. Besides, pure supervised learning suffers from covariate shift, where the accumulation of minor execution errors drives the agent into out-of-distribution states \cite{rossReductionImitationLearning2011}. Unlike general manipulation where massive datasets are readily available~\cite{collaborationOpenXembodimentRobotic2024,wuRoboMINDBenchmarkMultiembodiment2025}, surgical data is relatively scarce, which makes imitation learning approach vulnerable to novel scenarios including unseen tissue configurations, lighting conditions, and tool-object interactions.

\subsection{Reinforcement Learning and Efficient Exploration}
Reinforcement learning (RL) has emerged as a powerful tool for autonomous skill acquisition through trial-and-error interaction. It has demonstrated remarkable capabilities across robot manipulation~\cite{guDeepReinforcementLearning2016}, navigation~\cite{mirowskiLearningNavigateComplex2017}, and locomotion~\cite{haarnojaLearningAgileSoccer2024}.

Prior work has also verified the feasibility of applying RL to surgical tasks. Platforms such as SurRoL~\cite{xuSurRoLOpensourceReinforcement2021}, AMBF-RL~\cite{varierAMBFRLRealtimeSimulation2022}, Surgical Gym~\cite{schmidgallSurgicalGymHighperformance2024a}, and ORBIT-Surgical~\cite{yuORBITsurgicalOpensimulationFramework2024a} provide fine-grained simulation environments that support RL training. However, surgical automation introduces additional challenges due to its stringent precision requirements, complex tissue dynamics~\cite{wang2025tadf}, and inherent partial observability. As highlighted in the benchmark study of~\cite{wuSurgicAIHierarchicalPlatform2025}, conventional RL algorithms struggle with these precise surgical tasks because the required accuracy lies far beyond the reach of random exploration. To mitigate this issue, approaches such as DEX~\cite{huangDemonstrationguidedReinforcementLearning2023} leverage demonstration-guided exploration to navigate sparse reward landscapes, while~\cite{bendikas2023learning} proposes a demonstration-free strategy that identifies exploratory bottlenecks and guides the agent toward critical states. SurgicAI~\cite{wuSurgicAIHierarchicalPlatform2025} further alleviates exploration difficulties in long-horizon tasks by employing a hierarchical RL framework that decomposes complex surgical procedures into manageable sub-tasks.

Despite these advances, a significant limitation remains:
most successful surgical RL works rely on low-dimensional privileged states (e.g., object poses and velocities), whereas real-world clinical environments primarily provide high-dimensional visual observations. Recent work by
Jin et al. \cite{wuSurgicAIHierarchicalPlatform2025} highlights the suboptimal performance of current end-to-end learning approaches in this domain. While some studies attempt to bridge this gap by integrating perceptual models to extract low-dimensional states from images~\cite{longSurgicalEmbodiedIntelligence2025,dingRobustAutomationSurgical2024a}, these methods often require extensive prompt engineering and struggle to accurately parameterize complex object. Consequently, there is a critical need for methodologies capable of robust end-to-end learning directly from high-dimensional visual inputs.

\subsection{Finetuning Imitation Policies via Reinforcement Learning}
RL finetuning offers a promising solution to the limitations of pure IL by allowing policies to refine their behavior through interaction and reward feedback. A straightforward approach is to initialize an RL policy from a pre-trained IL model. Methods such as DAPG~\cite{rajeswaranLearningComplexDexterous2018} and AWAC~\cite{nairAWACAcceleratingOnline2021} use demonstrations to constrain policy updates and stabilize learning. However, modern high-capacity models—particularly those based on chunking or diffusion—are challenging to finetune directly; naive gradient updates often lead to catastrophic forgetting and unstable optimization~\cite{ankileResidualOffpolicyRL2025}. Recent work attempts to address this by adapting the RL formulation to the model architecture: DPPO~\cite{renDiffusionPolicyPolicy2024} and DiWA~\cite{chandraDiWADiffusionPolicy2025} treat the denoising process itself as a Markov Decision Process and performs online policy gradients, while ConRFT~\cite{chenConRFTReinforcedFinetuning2025} and SRPO~\cite{feiSRPOSelfReferentialPolicy2025a} leverage consistency models or self-referential optimization to align VLA outputs with reward signals without destabilizing the base model. Similarly, DSRL~\cite{wagenmakerSteeringYourDiffusion2025} improves sample efficiency by conducting RL in the latent space of diffusion policies.

However, direct finetuning is often tailored to a particular IL architecture and does not generalize across different backbones. An alternative paradigm is Residual Reinforcement Learning, in which a lightweight policy learns an additive correction to a frozen base policy~\cite{silverResidualPolicyLearning2019,johanninkResidualReinforcementLearning2018,ankileImitationRefinementResidual2024}. This decomposition enables plug-and-play refinement of diverse large policies in a model-agnostic manner without requiring access to their internal structure. For example, ResiP~\cite{ankileImitationRefinementResidual2024} integrates multi-step BC chunking with single-step residual learning to improve robotic assembly, and similar ideas have been applied to humanoid locomotion~\cite{heASAPAligningSimulation2025,sunRobotDancingResidualactionReinforcement2025}, dexterous manipulation~\cite{zhaoResMimicGeneralMotion2025,garcia-hernandoPhysicsbasedDexterousManipulations2020,liHybridFrameworkUsing2025}, and autonomous driving~\cite{NamealgoResidualMethod}. Yet, applications of residual correction framework in the surgical domain remain underexplored, where the residual correction must be both precise enough to improve task success and conservative enough to avoid destabilizing safety-critical behaviors.
Closely related to our work, Policy Decorator~\cite{yuanPolicyDecoratorModelagnostic2024} introduces a model-agnostic residual wrapper with
scheduled exploration, gradually increasing the contribution of the residual policy to avoid disrupting the frozen base policy during early
training. ResFiT~\cite{ankileResidualOffpolicyRL2025} further improves residual off-policy RL by incorporating offline expert data into the
replay buffer, reducing the exploration burden in high-dimensional manipulation. Our method shares the model-agnostic residual formulation with
these methods, but is specifically designed for image-based surgical manipulation under sparse rewards and high-precision constraints. It
does not rely solely on online exploration for residual improvement, but also exploits offline residual corrections
through retrieval-guided residual supervision. Going beyond ResFiT, which primarily uses prior data as replay experience, our framework performs
k-nearest-neighbor matching and constructs value-filtered residual targets to guide actor
updates.
In addition, we use an asymmetric actor-critic architecture in which the critic leverages privileged surgical state and goal
information, while the actor network remains conditioned only on deployable visual-proprioceptive observations during training.

\begin{figure*}[!t]
  \centering
  \includegraphics[width=0.85\linewidth]{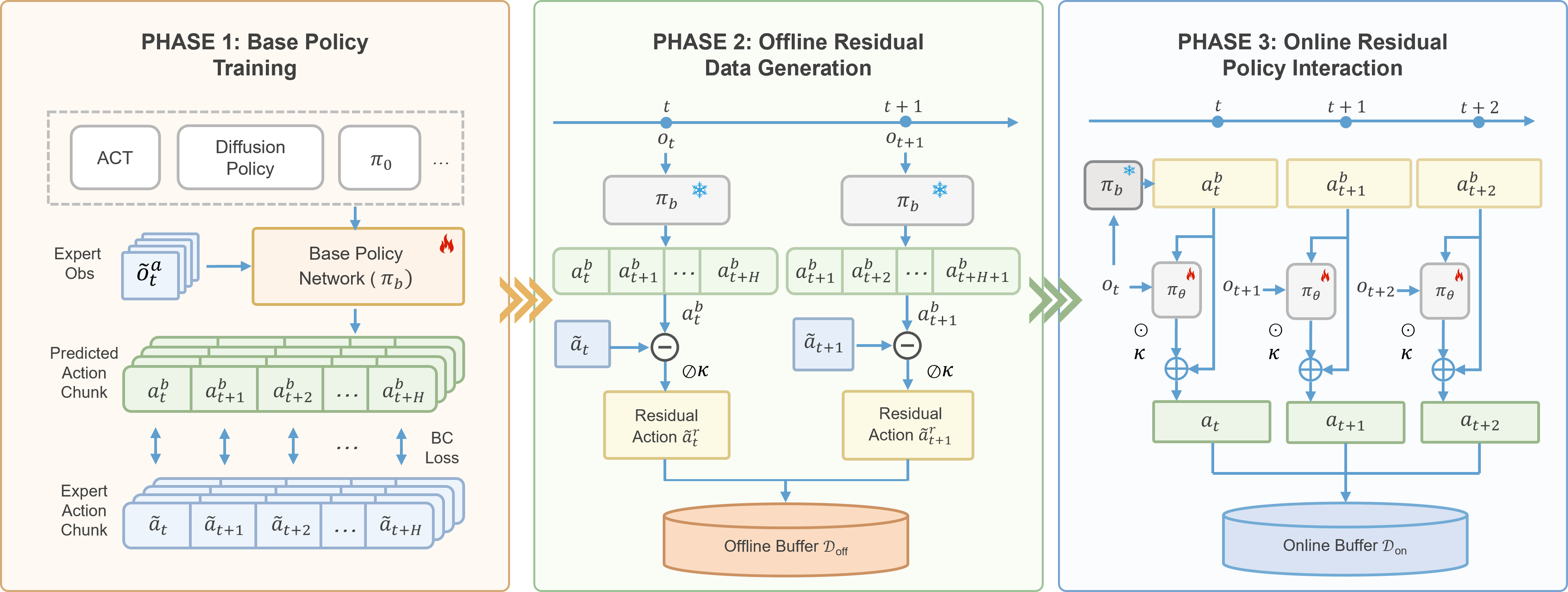}
  \caption{Three-phase workflow of the proposed residual learning framework.
\textbf{Phase 1 (Base Policy Training):} A base visuomotor policy $\pi_b$ is trained via behavior cloning to predict a smooth action chunk $\{a^b_t, \dots, a^b_{t+H}\}$.
\textbf{Phase 2 (Offline Residual Data Generation):} The pre-trained base policy is frozen (indicated by the snowflake). The discrepancy between the ground-truth expert action $\tilde{a}_t$ and the base policy's proposal $a^b_t$ is computed to generate expert residual actions $\tilde{a}^r_t$, which are stored in the offline buffer $\mathcal{D}_\text{off}$.
\textbf{Phase 3 (Online Residual Policy Learning):} The residual policy $\pi_{\theta}$ is trained via online interactions. It generates high-frequency closed-loop corrections that are added to the open-loop action chunks from the base policy to form the executed action $a_t$, storing transitions in the online buffer for hybrid training as detailed in Section~\ref{subsec:knn_matching}.}
  \label{fig::workflow_overview}
\end{figure*}

\section{Background}
\label{sec:background}

\subsection{Problem Formulation}
\label{subsec:problem_formulation}

We formulate the problem of solving a surgical manipulation task as a Partially Observable Markov Decision Process (POMDP), defined by a tuple $\mathcal{M} = \langle \mathcal{S}, \mathcal{A}, \mathcal{P}, \mathcal{R}, \Omega, \mathcal{O}, \gamma \rangle$.

Here, $\mathcal{S}$ denotes the full state space, $\mathcal{A}$ the action space,
$\mathcal{P}(s_{t+1}\mid s_t, a_t)$ the transition dynamics,
$\mathcal{R}(s_t, a_t)$ the reward function,
$\Omega(o_t\mid s_t)$ the observation distribution,
$\mathcal{O}$ the observation space, and $\gamma \in (0,1)$ the discount factor.
At each time step $t$, the environment is in a full physical state $s_t = (x_t, g_t) \in \mathcal{S}$, where $x_t$ denotes \textit{privileged information} (e.g., exact object 6D pose with respect to the end-effector) accessible from the simulator, and $g_t$ represents the task goal.

Under partial observability, the full state $s_t$ is not directly accessible to the policy during execution. The agent instead receives an observation
$o_t \in \mathcal{O}$ sampled from $\Omega(o_t\mid s_t)$ and obtained
through onboard perception modules.
In our setting, the observation consists of encoded visual feature $I_t$ extracted from the vision backbone and proprioception $q_t$, i.e.,
$o_t = (I_t, q_t)$.
A policy in a POMDP maps from the current observations to actions and we consider stochastic policies of the form $\pi(a_t \mid o_t)$.

We adopt a residual policy formulation. A pretrained base policy $\pi_b$ first proposes a reference action $a^b_t \sim \pi_b(o_t)$.
The residual policy $\pi_\theta$ then conditions on both the same observation and the reference action to generate a residual correction,

formed as $a^r_t \sim \pi_\theta(\cdot|o_t, a^b_t)$. The final executed action $a_t \in \mathcal{A}$ is computed as $a_t = a^b_t + \kappa \odot a^r_t$, where $\kappa$ is a scaling factor constraining the exploration range. The objective is to maximize the expected discounted return $J = \mathbb{E}[\sum \gamma^t r_t]$ under a sparse, goal-conditioned reward function $\mathcal{R}$

, which is defined as $0$ if the distance between the object state and goal is within a threshold $\epsilon$ (success), and $-1$ otherwise. The detailed task specifications are provided in Section~\ref{subsec:exp_description}.

\subsection{Base Imitation Policy}
\label{subsec:base_policy}

Our framework assumes access to a pre-trained base policy $\pi_b$ capable of generating preliminary trajectories of surgical tasks.

Given a dataset $\mathcal{D}_{\text{sim}}$ consisting of trajectory $\tau_i = \{(o_t, a_t)\}_{t=1}^T$,
each containing a sequence of observations and expert actions with fixed time horizon.
The base policy is trained to approximate the

behavior of an expert by maximizing the likelihood of the expert actions given the observations, with the objective $\mathcal{L}_{\text{BC}} = \mathbb{E}_{\tau \sim \mathcal{D}_{\text{sim}}} [ - \log \pi_b(a_t | o_t) ]$.

We instantiate the base policy with three representative chunk-generating
visuomotor backbones to demonstrate that SHARP can refine different
pre-trained imitation policies $\pi_b$ without modifying their internal architectures.
Specifically, we use Action Chunking Transformer (ACT), Diffusion Policy, and $\pi_0$ as detailed in Table \ref{tab:act_hparams}, \ref{tab:diffusion_hparams}, and \ref{tab:pi0_hparams}. Each of them employs a different mechanism for action generation, and they are used to demonstrate the versatility of our residual framework.
To handle high-frequency control, these models predict a sequence of future actions (an action chunk) $\mathbf{a}_t = [a^b_t, \dots, a^b_{t+H}]$ at each time step rather than a single action, where $H$ denotes the prediction horizon. During inference, we execute a subset of this chunk corresponding to an execution horizon $T_{\text{exec}} \leq H$. While this action chunking strategy effectively reduces the decision-making frequency and improves smoothness, it inherently sacrifices the ability to make high-frequency closed-loop corrections. Once a chunk is committed to execution, the agent operates in an open-loop manner for $T_{\text{exec}}$ steps, making it vulnerable to dynamic disturbances and compounding errors. This limitation necessitates the introduction of our proposed residual policy, which re-introduces closed-loop reactivity at every time step.

\noindent\textit{Base-policy implementation details: Appendix, Sec.~\ref{supp:base_details}.}

\section{Methodologies}
\label{sec:methodology}

This paper proposes the Surgical Hybrid Asymmetric Residual Policy (SHARP), a surgical automation framework that bridges the gap between coarse
imitation learning policy and high-precision surgical manipulation. As illustrated in Fig.~\ref{fig::workflow_overview}, the overall pipeline
comprises three distinct phases: (1) \textbf{Base Policy Training}, where a visuomotor policy is learned via imitation learning to
provide stable, open-loop action chunks; (2) \textbf{Offline Residual Data Generation}, which constructs a dataset of expert corrective
actions with the discrepancy between the predictions of the base policy

and ground-truth expert demonstrations; and (3)
\textbf{Online Residual Policy Interaction}, where an asymmetric actor-critic agent learns to refine the base trajectory with
high-frequency, closed-loop corrections. The following subsections detail the formulation of our residual mechanism and the sample-efficient training strategy employed to optimize it.

\subsection{Asymmetric Residual Policy Mechanism}
\noindent\textit{Complete pseudocode: Algorithm~\ref{alg:residual_asym}.}

\label{subsec:residual_mechanism}

To bridge the gap between the coarse, open-loop trajectories generated by the base policy and the high-fidelity requirements of surgical manipulation, we introduce a residual learning framework. This module is designed to learn corrective actions that compensate for dynamic disturbances and simulation-to-reality gaps without discarding the prior knowledge embedded in the base policy.

To bootstrap the learning process before online interaction, we first construct an offline residual dataset $\mathcal{D}_{\text{off}}$ (Phase 2).
We query the pre-trained base policy $\pi_b$ with the observations in the expert demonstrations.
For each time step $t$, we compute the discrepancy between the ground-truth expert action $\tilde{a}_t$ and the action $a^b_t$ from the base policy.
The corresponding expert residual action $\tilde{a}^r_t$ is derived as $\tilde{a}^r_t = (\tilde{a}_t - a^b_t) \oslash \kappa$, where $\oslash$ denotes element-wise division.

Here, $\kappa$ is an action scale factor determined by the maximum absolute deviation observed across the dataset. The learned actor also explicitly constrains its normalized residual output using a \textit{tanh} bounded output layer, ensuring the residual space is normalized and bounded.
The resulting expert transitions are stored in $\mathcal{D}_{\mathrm{off}}$ for critic training, with the observation--action pairs $(o_t,\tilde{a}_t^r)$ additionally used for kNN-guided behavior cloning.

Building upon this formulation, we propose a hybrid control scheme that restores closed-loop reactivity to the open-loop base policy.
As illustrated in Phase 3, state-of-the-art base policies typically employ \textit{Action Chunking}, predicting a sequence of future actions

$\mathbf{a}^b_t = [a^b_t, \dots, a^b_{t+H}]$ to ensure temporal smoothness. However, directly executing this sequence results in an open-loop behavior vulnerable to disturbances. To address this, our residual policy $\pi_\theta$ operates at a high frequency, generating a single-step correction $a^r_t$ at every time step. The final executed action $a_t$ combines the current step of the base chunk with the real-time residual:
\begin{equation}
    a_t = \mathbf{a}^b_{t}[k] + \kappa \odot a^r_t, \quad a^r_t \sim \pi_\theta(\cdot | o_t, a^b_t)
\end{equation}
where

$\mathbf{a}^b_{t}[k]$ denotes the specific action corresponding to time $t$ from the active base chunk. This mechanism allows the robot to follow the smooth global trend of the base policy while making precise, high-frequency adjustments via the residual network.

Conventional actor-critic architectures typically condition both networks on identical observations, which
often suffer from high variance and slow convergence when applied to high-fidelity manipulation tasks,
as the critic struggles to infer latent physical states (e.g., contact dynamics) directly from visual observations.
To address the inherent partial observability of image-based control, we adopt an asymmetric actor-critic framework. Specifically, we decouple the information available to the actor and critic during training.
The critic ensemble $\left\{Q_{\phi_i}\right\}_{i=1}^{N_Q}$ is augmented with privileged state information $x_t$ (e.g., end-effector and object poses) and task goals $g_t$ (e.g., desired object positions), enabling accurate value estimation.

In our settings, the critic parameters $\phi_i$ are optimized by minimizing the Bellman error over mini-batches $\mathcal{B}$ sampled from the replay buffer $\mathcal{D}$, which comprises offline buffer $\mathcal{D}_{\mathrm{off}}$ obtained from residual data generation stage in phase 2, and the online buffer $\mathcal{D}_{\mathrm{on}}$ collected from interactive rollouts in phase 3:

\begin{equation}
    \mathcal{L}_{Q}(\phi) = \mathbb{E}_{\mathcal{D}}\left[ \frac{1}{|\mathcal{B}|}\sum_{i} \left( Q_{\phi_i}(x_t, g_t, a^r_t) - y_t \right)^2 \right]
\end{equation}

where $y_t$ is the target value follows the Soft Actor–Critic (SAC) formulation:
\begin{equation}
    \begin{aligned}
    y_t = r_t + \gamma \Bigl(&\min_j Q_{\bar{\phi}_j}(x_{t+1}, g_{t+1}, a^r_{t+1}) \\
    &- \alpha \log \pi_\theta(a_{t+1}^r | o_{t+1}, a_{t+1}^b) \Bigr)
    \end{aligned}
\end{equation}
and $\bar{\phi}_j$ denotes the parameters of the target critic networks.

Conversely, the residual actor $\pi_\theta$, which relies solely on partial observations $o_t$ and base action reference $a_t^b$ for real-world deployability, is updated by maximizing the entropy-regularized Q-value:
\begin{equation}
    \begin{aligned}
    \mathcal{L}_{\pi}(\theta)=\mathbb{E}_{\mathcal{B}_{\mathrm{on}}}\Bigl[&\alpha \log \pi_\theta\left(a_t^r \mid o_t, a_t^b\right) \\
    &-\min _i Q_{\phi_i}\left(x_t, g_t, a^r_t\right)\Bigr]
    \end{aligned}
\end{equation}

$\mathcal{B}_{\mathrm{on}}$ here denotes mini-batches sampled from  $\mathcal{D}_{\mathrm{on}}$.

This asymmetric design allows the critic to serve as a privileged oracle during training, substantially reducing gradient variance and stabilizing learning. At the same time, full-state knowledge is implicitly distilled into the vision-based actor, enabling the final policy to rely exclusively on sensory inputs available at deployment while retaining high-precision control performance.

\subsection{Retrieval-guided Residual Supervision}
\label{subsec:knn_matching}

While the asymmetric actor-critic architecture facilitates efficient gradient updates, learning the residual policy from scratch remains sample-inefficient due to the sparsity of rewards. To accelerate this process, we leverage the offline residual dataset $\mathcal{D}_{\text{off}}$ generated in Phase 2. This dataset contains residual corrections derived from successful expert demonstrations and therefore provides local corrective priors for states near the expert distribution.

Directly retrieving demonstrations in the raw image space can be unreliable, especially when visual observations are affected by pixel-level variations such as lighting, background changes, or small viewpoint shifts. We therefore perform k-nearest-neighbor matching in the residual actor observation space. As shown in Fig.~\ref{fig::workflow_residual}, the actor observation $o_t$ combines the encoded visual feature with proprioceptive information. The visual backbone, pretrained on a large-scale dataset, is expected to implicitly capture task-relevant cues such as tool pose, object configuration, and execution stage, while the proprioceptive input provides the robot's internal state.

Nearest neighbors are then selected according to Euclidean distance in this feature space.
During the online update phase, for a given query observation $o_t$ in the current batch, we retrieve the $k$ nearest neighbors from the offline buffer $\mathcal{D}_{\text{off}}$ based on the Euclidean distance in the observation space. Let $\mathcal{N}_k(o_t)$ denote the set of indices for these neighbors.
We compute a guided reference residual action $\hat{a}^r_t$ using a distance-weighted average of the retrieved residual actions $\{\tilde{a}^r_j\}_{j \in \mathcal{N}_k}$:
\begin{equation}
    \hat{a}^r_t = \sum_{j \in \mathcal{N}_k(o_t)} \frac{e^{-\beta \|o_t - \tilde{o}^{(j)}_t\|_2}}{\sum_{m \in \mathcal{N}_k} e^{-\beta \|o_t - \tilde{o}^{(m)}_t\|_2}} \tilde{a}^r_j
\end{equation}
where $\beta$ is a temperature parameter controlling the sensitivity of the weighting.

However, blindly mimicking the retrieved actions can limit the policy's asymptotic performance, particularly when the learner surpasses the quality of the offline data. To address this, we introduce a Q-filter mechanism. This mechanism selectively applies the imitation loss only when the retrieved action $\hat{a}^r_t$ yields a higher expected value than the current policy's action $a^r_t$. The filter mask is defined as:
\begin{equation}
    Q_{\mathrm{filter}} = \mathbb{I}\big[Q_{\bar{\phi}}(x_t, g_t, \hat{a}^r_t) \ge Q_{\bar{\phi}}(x_t, g_t, a^r_t)\big]
\end{equation}
where $\mathbb{I}[\cdot]$ is the indicator function and $Q_{\bar{\phi}}$ is the target critic. This ensures that the offline data acts as a lower-bound guide rather than a strict constraint. The final guided behavior cloning loss is formulated as:
\begin{equation}
    \mathcal{L}_{\text{BC}} = \mathbb{E}_{(o_t, x_t) \sim \mathcal{D}_{\text{on}}} \left[ Q_{\mathrm{filter}} \cdot \| a^r_t - \hat{a}^r_t \|_2^2 \right]
\end{equation}
By integrating this objective, the actor is encouraged to follow the offline demonstration only when it offers a superior trajectory, thereby avoiding local optima constrained by the static dataset.

\subsection{Hybrid Sampling and Progressive Exploration}
\label{subsec:hybrid_sampling}

To ensure stable convergence and further address the challenge of sparse rewards in high-fidelity surgical tasks, we employ a dual-buffer training strategy combined with a scheduled exploration mechanism. This approach prevents the catastrophic performance drops often associated with residual learning and ensures a consistent stream of positive training signals.

\subsubsection{Hybrid Data Integration}
Standard online reinforcement learning often suffers from "catastrophic forgetting," where the agent overwrites proficient behaviors with failed exploration attempts. To mitigate this, we adopt a hybrid sampling strategy inspired by Reinforcement Learning with Prior Data (RLPD) \cite{ballEfficientOnlineReinforcement2023}. We maintain two distinct replay buffers:

(i) An Offline Buffer $\mathcal{D}_{\text{off}}$, containing the expert residual demonstrations generated in Phase 2. These trajectories represent successful task completions with high-quality corrections.

(ii) An Online Buffer $\mathcal{D}_{\text{on}}$, which operates as a standard FIFO queue storing the agent's recent interactions.\\
\\
During the critic update, we sample a mini-batch $\mathcal{B}$ composed of a fixed ratio (typically $50\%$) of transitions from $\mathcal{D}_{\text{off}}$ and $50\%$ from $\mathcal{D}_{\text{on}}$. This explicitly functions as a successful experience replay mechanism. By forcing the agent to train on expert successes in every batch, we alleviate the exploration difficulty inherent in sparse-reward environments, ensuring the value function remains grounded even when the online policy temporarily fails to solve the task.

\subsubsection{Scheduled Progressive Exploration}
Directly injecting a randomly initialized residual policy into the control loop can dangerously perturb the proficient base policy, causing the agent to diverge into unrecoverable states early in training. To solve this, we implement a progressive exploration schedule, effectively acting as a "policy decorator" that smoothly transitions the agent from imitation to refinement.

We define a gating probability $p_t$ that increases linearly over a schedule length $T_{\text{sched}}$:
\begin{equation}
    p_t = \min\left(1, \frac{t}{T_{\text{sched}}}\right)
\end{equation}
where $t$ is the current environment step. At each time step, we sample a uniform random variable $u \sim \mathcal{U}(0,1)$. The residual action is applied only if $u < p_t$; otherwise, it is masked to zero:
\begin{equation}
    a_t = a^b_t + \mathbb{I}(u < p_t) \cdot (\kappa \odot a^r_t)
\end{equation}
This mechanism ensures that in the initial phase ($t \ll T_{\text{sched}}$), the robot behavior is dominated by the base policy, allowing the agent to collect high-quality on-policy data that remains close to the expert distribution. As training progresses, the residual contribution is gradually fully integrated, enabling the fine-grained corrections required for high-fidelity manipulation.

\section{Experiment}
\label{sec:experiment}

\subsection{Experimental Settings}
\label{subsec:exp_description}

The experiments are conducted in SurRoL~\cite{xuSurRoLOpensourceReinforcement2021},
an open-source surgical simulation environment that replicates the da Vinci robot configuration and is compatible with the dVRK system~\cite{kazanzidesOpensourceResearchKit2014}. SurRoL provides a diverse set of gym-based surgical scenarios,
including single-arm tasks (e.g., \textit{NeedlePick}, \textit{NeedleReach}), bimanual PSM tasks (e.g., \textit{NeedleRegrasp}, \textit{BiPegTransfer}),
and ECM tasks (e.g., \textit{StaticTrack}, \textit{MisOrient}), along with real-time physics-based interaction.
This work follows the original task settings defined in SurRoL, including the success criteria, reward formulation, and action space design.

Table~\ref{tab:task_specs} provides detailed descriptions of the surgical manipulation tasks employed for evaluation, along with the corresponding dimensions of actor and critic inputs for the residual policy. Notably, the residual actor operates on the same observation space as the base policy, with the addition of the base action as a reference input.

Unified implementation and evaluation protocol are employed to test the algorithmic performance.
All experiments were conducted on a high-performance computing cluster equipped with NVIDIA RTX 5880 Ada GPUs. The models were implemented in PyTorch 2.6.0 with Python 3.11.
For the base policy training, we adopt a standard Behavior Cloning (BC) approach to train this policy using a dataset $\mathcal{D}_{\text{sim}}$ consisting of 300 expert trajectories per task collected in simulation via script policy.
For the residual RL policies, the results are averaged over 100 evaluation trajectories under domain randomization for each task, following the task specifications summarized in Table~\ref{tab:task_specs}.

We evaluate performance using the following metrics:

\noindent \textbf{Success rate}, defined as the fraction of episodes that successfully reach the goal within the task-specific threshold (Fig.~\ref{fig::learning_curves_ACT}, Table~\ref{tab:surrol_residual}).

\noindent \textbf{End-Effector Jerk:} To quantify motion smoothness, we compute the jerk, defined as the second derivative of velocity with respect to time. For a trajectory of length $T$, the mean dimensionless jerk is calculated as:
    \begin{equation}
        \mathcal{J} = \frac{1}{T} \sum_{t=0}^{T-1} \left\| \frac{d^2 \mathbf{v}_t}{dt^2} \right\|_2 \approx \frac{1}{T} \sum_{t=0}^{T-1} \left\| \frac{\mathbf{a}_{t+1} - \mathbf{a}_t}{\Delta t} \right\|_2
    \end{equation}
    where $\mathbf{a}_t$ is the acceleration at step $t$. Lower values indicate smoother, less oscillatory motion.

\noindent \textbf{Trajectory length}, computed as the cumulative end-effector displacement per episode, reflecting motion efficiency.

The key hyperparameters of the base policy models are detailed in Table \ref{tab:act_hparams}, \ref{tab:diffusion_hparams}, and \ref{tab:pi0_hparams}.

All reported results are averaged over 100 evaluation trajectories with domain randomization applied to object poses and lighting conditions as specified in Table~\ref{tab:task_specs}.

\subsection{Baseline Details}
\noindent\textit{Residual and non-residual baseline descriptions: Appendix, Secs.~\ref{subsec:residual_baselines} and~\ref{subsec:non_residual_baselines}.}

\begin{table*}[!t]
\centering
\caption{Success rate (\%) on surgical manipulation tasks.\protect\\
All residual RL methods use the same frozen ACT base policy.}
\label{tab:surrol_residual}
\renewcommand{\arraystretch}{1.12}
\setlength{\tabcolsep}{5pt}
\begin{adjustbox}{max width=\linewidth}
\begin{tabular}{@{}l*{8}{r}@{}}
\toprule
& \multicolumn{7}{c}{Task} & \\
\cmidrule(lr){2-8}
Method & NeedleReach & NeedlePick & GauzeRetrieve
& PegTransfer & BiPegTransfer & NeedleRegrasp & MatchBoard & Avg. \\
\midrule
\multicolumn{9}{@{}l}{\textit{(a) Non-residual policies}} \\
\addlinespace[2pt]
VINN~\cite{pariSurprisingEffectivenessRepresentation2021} & 60.00 & 1.00 & 0.00 & 0.00 & 0.00 & 0.00 & 0.00 & 8.71 \\
DEX~\cite{huangDemonstrationguidedReinforcementLearning2023} & 81.00 & 0.00 & 0.00 & 0.00 & 0.00 & 0.00 & 0.00 & 11.57 \\
RLPD~\cite{ballEfficientOnlineReinforcement2023} & 83.00 & 0.00 & 0.00 & 0.00 & 0.00 & 0.00 & 0.00 & 11.86 \\
ACT & 99.00 & 75.00 & 71.00 & 51.00 & 40.00 & 32.00 & 22.00 & 55.71 \\
\midrule
\multicolumn{9}{@{}l}{\textit{(b) Residual RL policies}} \\
\addlinespace[2pt]
SAC~\cite{haarnojaSoftActorcriticOffpolicy2018} & 100.00 & 39.00 & 24.00 & 36.00 & 0.00 & 56.00 & 0.00 & 36.43 \\
SAC w. scale & 100.00 & 89.00 & 69.00 & 48.00 & 8.00 & 73.00 & 9.00 & 56.57 \\
ResFiT~\cite{ankileResidualOffpolicyRL2025} & 100.00 & 64.00 & 83.00 & 54.00 & 10.00 & 83.00 & 25.00 & 59.86 \\
ResFiT w. schedule & 100.00 & 77.00 & \textbf{94.00} & 65.00 & 35.00 & \textbf{96.00} & 34.00 & 71.57 \\
Policy Decorator~\cite{yuanPolicyDecoratorModelagnostic2024} & 100.00 & 91.00 & 92.00 & 62.00 & 14.00 & 92.00 & 17.00 & 66.86 \\
\textbf{SHARP (Ours)} & 100.00 & \textbf{97.00} & 91.00 & \textbf{95.00} & \textbf{88.00} & 94.00 & \textbf{50.00} & \textbf{87.86} \\
\bottomrule
\end{tabular}
\end{adjustbox}
\end{table*}

\subsection{Main Results}
\subsubsection{Overall Task Performance with ACT Base Policy}
\label{subsubsec:overall_results}
Table~\ref{tab:surrol_residual} summarizes the success rates across seven surgical manipulation tasks using ACT as the base policy. SHARP achieves the best overall performance, with an average success rate of 87.86\%, outperforming the second-best baseline (ResFiT with progressive scheduling) by 16\%, and improving upon the non-residual ACT base policy by over 32\%.

SHARP consistently attains over 90\% success on most tasks. Notably, on challenging high-precision and bimanual tasks, the performance gains are particularly pronounced:
\begin{itemize}
    \item \textbf{BiPegTransfer}: SHARP achieves 88\% success, more than doubling the performance of strong residual baselines such as Policy Decorator (14\%) and ResFiT with scheduling (35\%).
    \item \textbf{MatchBoard}: SHARP reaches 50\% success, compared to 17--34\% for competing residual methods.
    \item \textbf{PegTransfer}: SHARP achieves 95\% success, significantly outperforming all baselines.
\end{itemize}
On tasks already near saturation under imitation learning (e.g., NeedleReach), SHARP preserves perfect performance, indicating that residual refinement does not degrade well-learned behaviors.

\begin{figure*}[!t]
  \centering
  \includegraphics[width=0.9\linewidth]{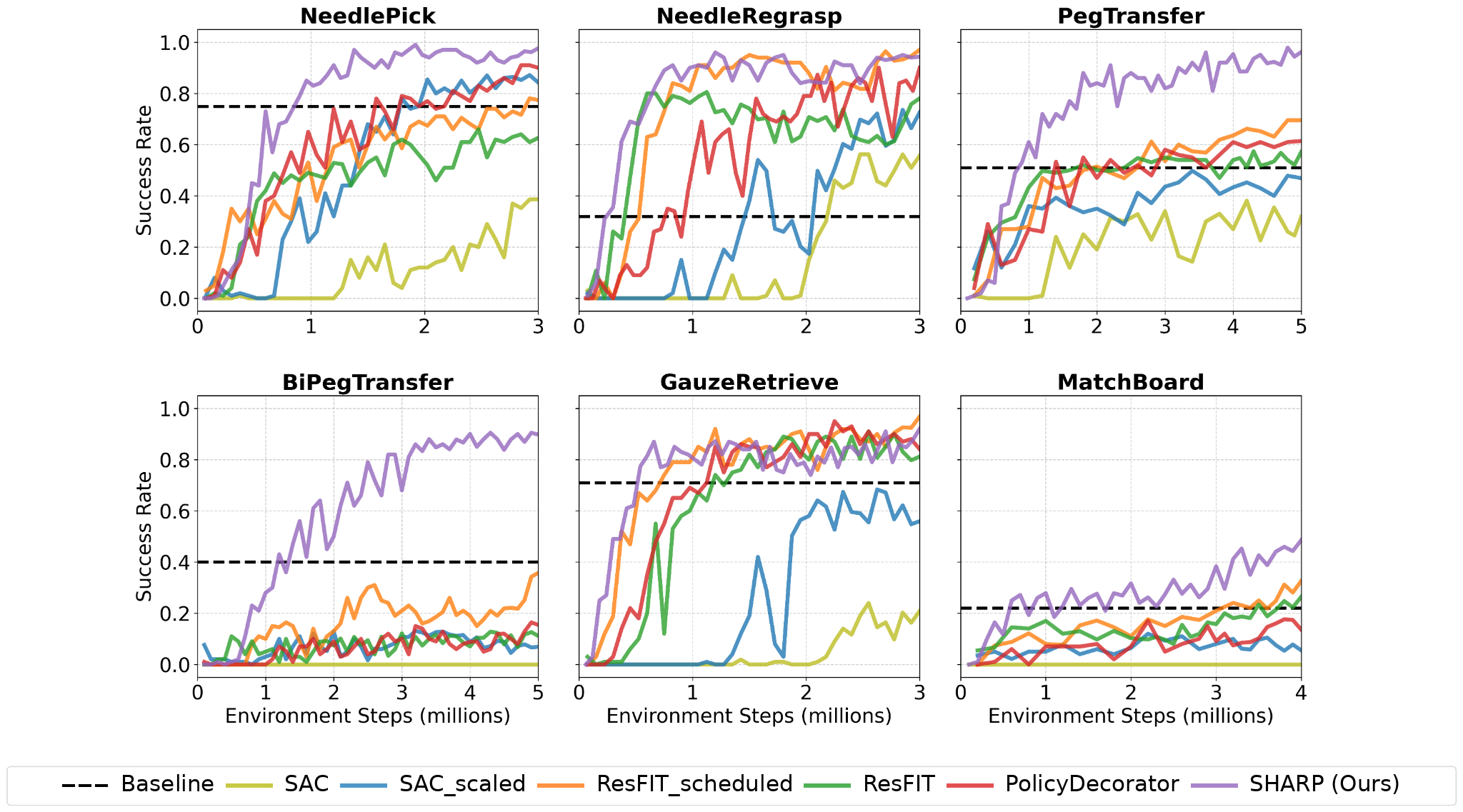}
  \caption{Learning curves on six surgical manipulation tasks
    (NeedlePick, NeedleRegrasp, PegTransfer, BiPegTransfer, GauzeRetrieve,
    and MatchBoard), each shown in a separate panel, using an Action
    Chunking Transformer (ACT) as the frozen base policy. The $x$-axis
    denotes the number of online environment interaction steps (in
    millions) and the $y$-axis denotes task success rate, evaluated over
    100 episodes every 100k steps under domain randomization of object
    poses and lighting conditions. The horizontal black dashed line
    (``Baseline'') indicates the success rate of the non-residual ACT base
    policy and serves as a fixed reference. The colored solid curves
    compare our method SHARP (purple) against residual RL baselines built
    on the \emph{same} ACT base policy: SAC (yellow), SAC\_scaled (blue),
    ResFiT (green), ResFiT\_scheduled (orange), and Policy Decorator
    (red). NeedleReach is omitted as it is already near-saturated under the base policy (see
    Table~\ref{tab:surrol_residual}). SHARP converges faster and reaches higher
    asymptotic success than all baselines across every task.}
  \label{fig::learning_curves_ACT}
\end{figure*}

Fig.~\ref{fig::learning_curves_ACT} further demonstrates that SHARP exhibits superior sample efficiency across all tasks, converging faster and to higher asymptotic performance than all baselines.

\begin{table}[!htp]
\centering
\caption{Success rate (\%) on surgical manipulation tasks with other base policy.}
\label{tab:dp_pi0_residual}
\begin{adjustbox}{max width=0.9\linewidth}
\begin{tabular}{l lccc}
\toprule
 & \multirow{2}{*}{Algorithm} & \multicolumn{3}{c}{Task} \\
\cmidrule(lr){3-5}
 & & NeedlePick & PegTransfer & NeedleRegrasp \\
\midrule
\multirow{2}{*}{DP}
 & Non-residual & 35.00 & 20.00 & 26.00 \\
 & SHARP (Ours)        & \textbf{94.00} & \textbf{62.00} & \textbf{80.00} \\
\midrule
\multirow{2}{*}{Pi0}
 & Non-residual & 21.00 & 7.00  & 3.00 \\
 & SHARP (Ours)        & \textbf{92.00} & \textbf{31.00} & 0.00 \\
\bottomrule
\end{tabular}
\end{adjustbox}
\end{table}

\subsubsection{Generalization to Other Base Policies}
\noindent\textit{Additional learning curves: Fig.~\ref{fig::learning_curves_DP}.}

To demonstrate the plug-and-play nature of SHARP, we evaluate it on Diffusion Policy (DP) and $\pi_0$ base policies (Table~\ref{tab:dp_pi0_residual}). Without any architecture-specific modification, SHARP improves DP performance from 35\% to 94\% on NeedlePick, representing a 59\% absolute improvement. On PegTransfer and NeedleRegrasp, SHARP nearly triples the success rate compared to the non-residual DP baseline.

For $\pi_0$, performance without residual learning is notably poor in surgical scenarios, likely due to pretraining on general robotic datasets that lack surgical-specific dynamics. Nevertheless, SHARP improves NeedlePick success from 21\% to 92\%, and PegTransfer from 7\% to 31\%. SHARP fails to learn NeedleRegrasp in this case, which we attribute to the extremely weak base policy providing insufficient guidance for effective exploration. This result suggests that while SHARP can significantly amplify a reasonable base policy, it remains dependent on a minimal level of prior competence.

\subsection{Ablation Study}

\begin{figure}[htp]
  \centering
  \includegraphics[width=1.0\linewidth]{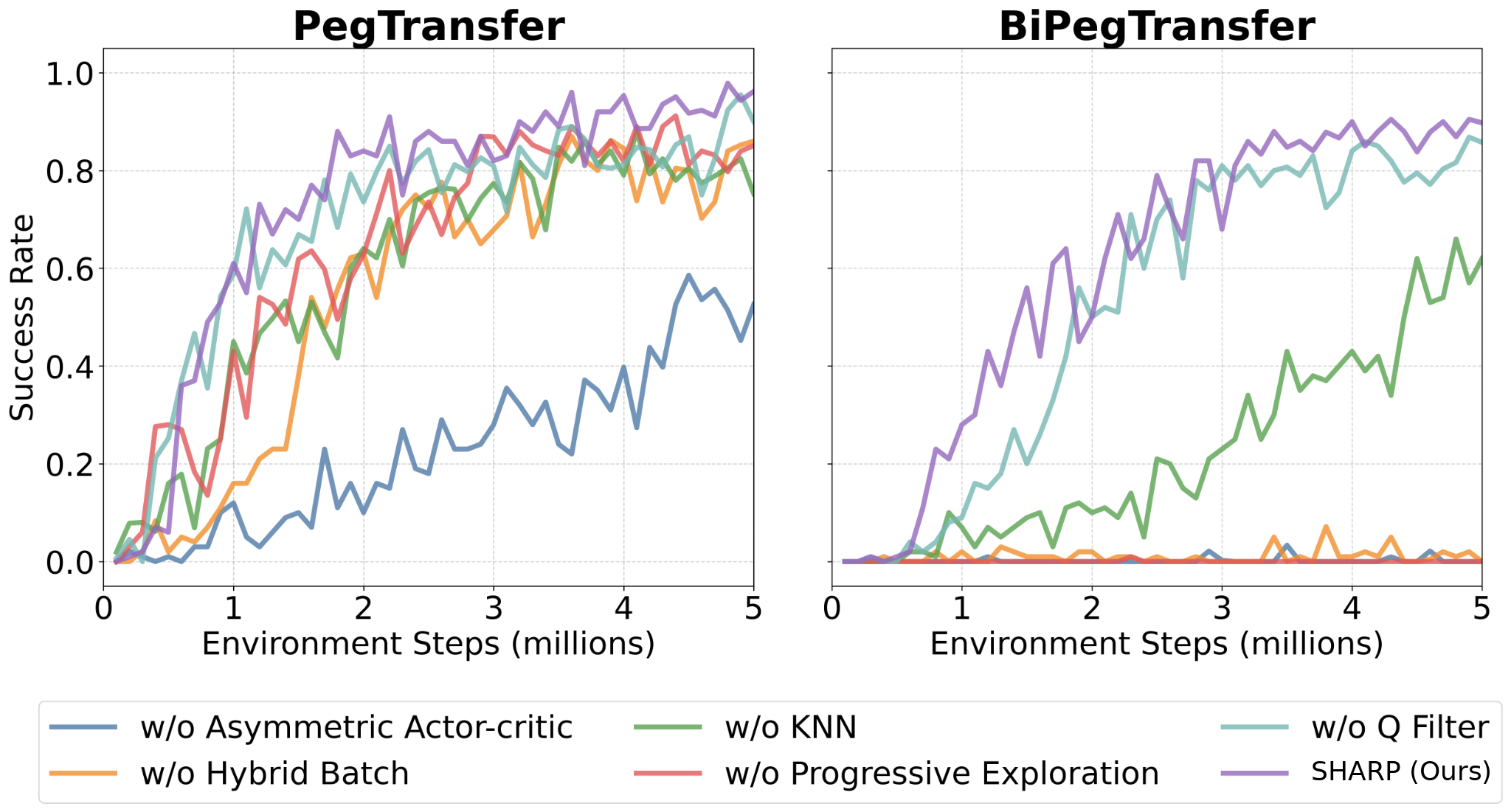}
  \caption{\textbf{Ablation study on selected tasks.}
    The learning curves over 5 million environment steps. The full SHARP method (purple line) is compared against five variants, each with a single component removed: asymmetric actor-critic, hybrid batch sampling, kNN-guided matching, progressive exploration, and Q-filter.}
  \label{fig::learning_curves_ablation}
\end{figure}

To isolate the contribution of each design choice in SHARP, we conduct a
component-wise ablation on the two most demanding tasks, BiPegTransfer and
PegTransfer, removing one component at a time while holding all other settings
consistent. The learning curves over 5 million environment steps are reported in
Fig.~\ref{fig::learning_curves_ablation}, in which the full method (purple) is compared against
five leave-one-out variants. Every component contributes positively on both
tasks; however, their relative importance differs substantially, and the
failure modes that each component prevents closely mirror those observed among
the residual baselines in Section~\ref{subsubsec:overall_results}.

\textit{Asymmetric actor-critic.} Removing the asymmetric critic (blue) yields
the largest degradation among all single-component ablations. Because the actor
observes only high-dimensional images and proprioception, a symmetric critic
conditioned on the same partial observations is required to infer latent
physical quantities such as contact state and exact object pose directly from
pixels, which produces high-variance and poorly calibrated value estimates.
This limitation is precisely the bottleneck exhibited by ResFiT\_scheduled, the
second-best baseline. Although ResFiT\_scheduled combines offline data with
scheduled exploration, its standard actor-critic update converges slowly on
precise tasks and is unable to extract reliable $Q$-values from sparse rewards
in image-based surgical domains. By granting the critic access to privileged
simulation states and task goals during training, SHARP provides a low-variance
learning signal that is implicitly distilled into the vision-based actor. This
mechanism is found to be indispensable for overcoming the partial observability
inherent in these tasks.

\textit{Progressive exploration.} The necessity of a controlled exploration
schedule is most evident from a comparison of the residual baselines. Action
bounding alone offers only a partial remedy. Constraining the residual to a
safe region around the base trajectory raises the success rate of SAC from
$0\%$ to $8\%$ on BiPegTransfer, yet it does not address the instability caused
by injecting a randomly initialized residual into a proficient base policy.
Consequently, SAC\_scaled exhibits highly unstable learning curves
(Fig.~\ref{fig::learning_curves_ACT}), since aggressive early corrections shift the
policy distribution before the critic has converged. Removing progressive
exploration from SHARP reproduces this failure: on BiPegTransfer, the resulting
variant (red) collapses to near-zero success and performs worse than the naive
baselines. By gradually increasing the residual gating probability, the
schedule enables the agent to first collect on-policy data close to the expert
distribution and to commit to fine-grained refinement only at a later stage,
thereby stabilizing the transition from imitation to correction.

\textit{Hybrid batch sampling.} Sparse, goal-conditioned rewards render the
initial positive feedback difficult to obtain, particularly for bimanual
placement, where coordinated motion must succeed before any reward is observed.
This difficulty explains why most residual baselines degrade below the base
policy on BiPegTransfer and MatchBoard. Removing hybrid batch sampling (orange)
produces a comparably severe effect and drives BiPegTransfer success to near
zero. Maintaining a fixed fraction of expert residual transitions in every
update keeps the value function grounded in successful completions even when the
online policy temporarily fails, thereby providing the consistent positive
signal required to escape the sparse-reward regime.

\textit{Retrieval-guided residual supervision.} The retrieval-guided components refine
training rather than rescue it. Removing kNN matching (green) slows convergence
by withdrawing the local corrective priors that steer the actor toward
expert-like residuals near the demonstration distribution. The $Q$-filter has
the mildest effect among all ablations; nevertheless, its presence consistently
improves the asymptotic performance. By applying the imitation loss only when a
retrieved residual is predicted to outperform the current action, the
$Q$-filter allows the offline data to serve as a lower-bound guide rather than
a hard constraint, so that the learner is not capped by the quality of the
static dataset once it surpasses that quality.

In summary, the ablation results reveal a clear hierarchy among the proposed
components. The asymmetric critic, together with the two stabilization
mechanisms of progressive exploration and hybrid sampling, is necessary to
render learning feasible under partial observability and sparse rewards. Meanwhile,
retrieval-guided residual supervision, consisting of kNN matching and the $Q$-filter,
serves as an additional accelerator that improves both sample efficiency and asymptotic performance.

\subsection{Trajectory Quality and Motion Smoothness}
\begin{figure}[!htp]
  \centering
  \includegraphics[width=0.8\linewidth]{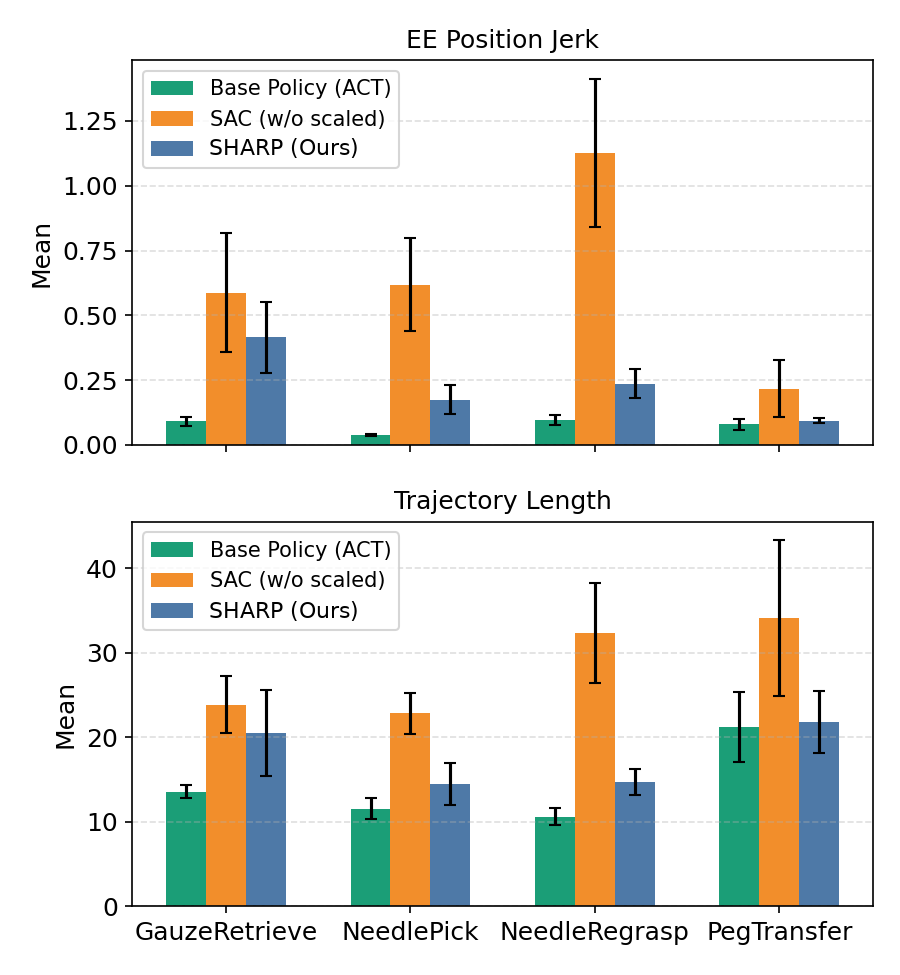}
\caption{\textbf{Quantitative comparison of trajectory smoothness and efficiency across four manipulation tasks.} \textbf{Top:} End-effector position jerk, representing high-frequency motion variations. Lower values indicate smoother, less oscillatory control. \textbf{Bottom:} Trajectory length, measuring the cumulative end-effector displacement per episode. Shorter paths indicate more direct and efficient task execution.}
  \label{fig::traj_stat_hist}
\end{figure}

Fig.~\ref{fig::traj_stat_hist} compares trajectory smoothness and efficiency among the base policy, SAC, and SHARP. For fair comparison, we only evaluate successful trajectories under identical random seeds and average results over the episodes.

\begin{figure*}[!t]
  \centering
  \includegraphics[width=0.9\textwidth]{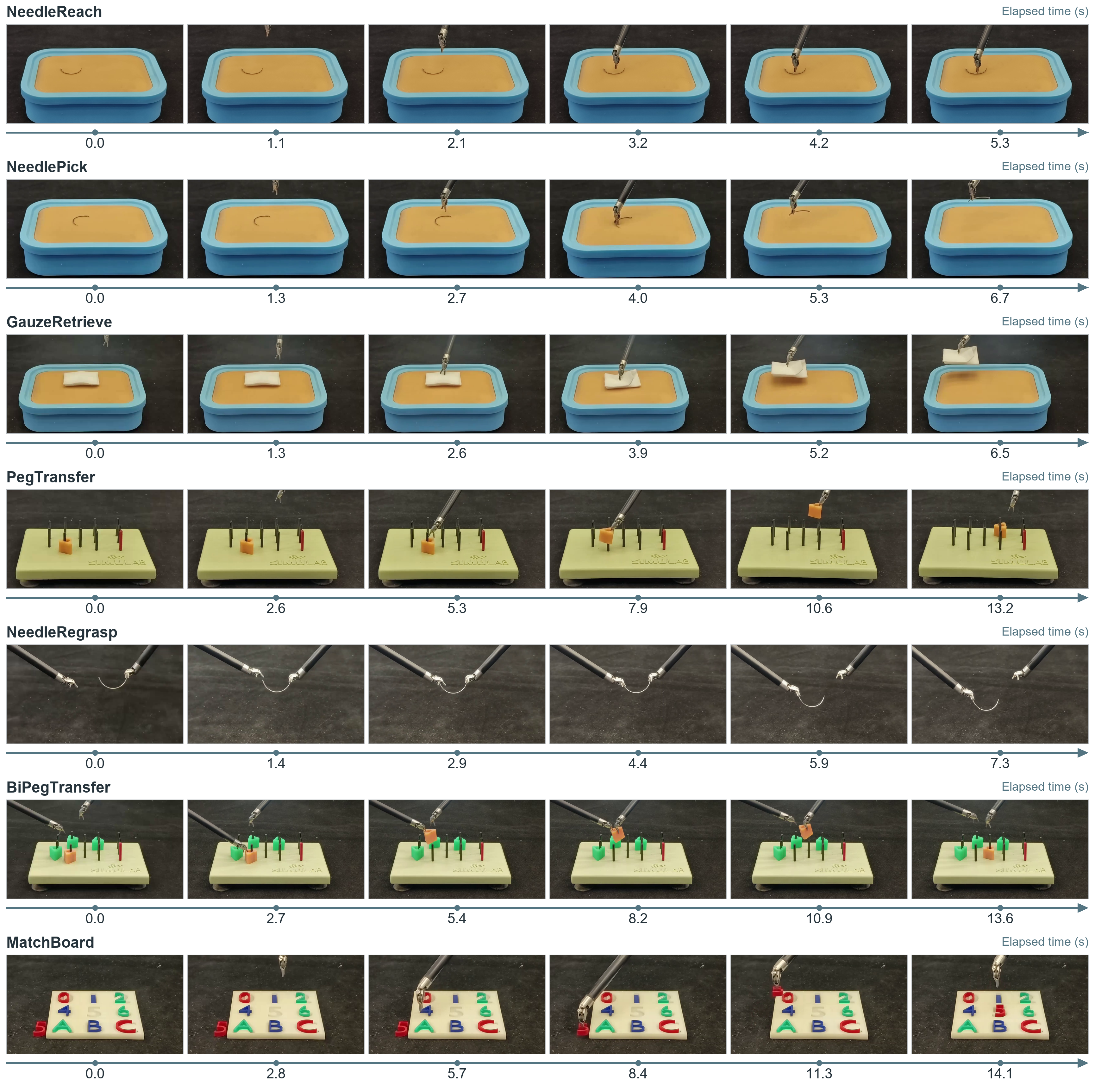}
  \caption{\textbf{SHARP Policy on a real DVRK System.} The robot and objects were initialized to match each simulated task configuration before trajectory replay. Each row shows six chronological keyframes from a single continuous execution, covering the initial configuration, key manipulation, and final task stage. The time axis beneath each row gives elapsed time in seconds relative to the first displayed frame.}
  \label{fig:real_robot_demo}
\end{figure*}

As expected, the base policy exhibits the shortest trajectories and thelowest jerk, having been trained directly from clean scripted demonstrations. However, with the proposed residual RL components, SHARP produces trajectories that are both smoother and more efficient than SAC, while remaining close to the base policy's motion quality. Specifically, SHARP reduces trajectory length by approximately 50\% in NeedleRegrasp and 38\% in NeedlePick, and reduces end-effector jerk by over 77\% in NeedleRegrasp and 50\% in PegTransfer. Moreover, SHARP exhibits smaller standard errors across tasks, indicating more consistent behavior.

Qualitative trajectory visualizations in Fig.~\ref{fig:trajectories} further corroborate these findings, showing that SHARP generates smoother and more direct motion compared to SAC, which suffers from pronounced jitter and oscillations.

\subsection{Deployment on the Physical Robot}
\label{subsec:real_robot}
To examine whether the motions generated by SHARP can be executed on hardware, we conduct physical demonstrations for the seven surgical manipulation tasks evaluated in simulation. For each task, we arrange the robot and object poses in the real workspace to match the corresponding simulated initial configuration. We then replay the trajectory obtained from SHARP policy inference on the physical robot and observe the resulting execution. Fig.~\ref{fig:real_robot_demo} shows representative frames from NeedleReach, NeedlePick, GauzeRetrieve, PegTransfer, NeedleRegrasp, BiPegTransfer, and MatchBoard. These demonstrations provide qualitative evidence that the policy-inferred motions can be executed in a matched physical setup.

\section{Limitations}

Although SHARP achieves strong empirical performance, several limitations
remain. First, the physical demonstrations use simulation-matched initial
configurations and replayed trajectories. They do not evaluate online
closed-loop correction, robustness to pose variation, or quantitative
success rates on hardware. SHARP has not been tested in clinical environments.

Second, the asymmetric actor-critic formulation uses privileged state
information during critic training, including object poses, end-effector
poses, and task goals. Such information is directly available in simulation
but is generally difficult to obtain in unstructured clinical settings like deformable tissue. As a
result, the current training procedure is best suited to structured
environments where these states can be defined and measured. Importantly,
this requirement is limited to training. At deployment, the actor receives
only visual and proprioceptive observations, and no privileged state is
needed for inference. This separation is essential for enabling eventual
transfer to real robotic systems.

Third, SHARP is designed to refine, rather than replace, a pre-trained base
policy. Its effectiveness therefore depends on the base policy providing a
reasonably informative initial behavior. As observed in the $\pi_0$
experiments on NeedleRegrasp, when the base policy is too weak to generate
meaningful task progress, the residual policy receives insufficient
exploration signal and fails to converge. Thus, SHARP can substantially
improve a moderately competent base policy, but it is not intended to recover
from a base policy that is entirely uninformative.

\section{Conclusion}

This paper presented the Surgical Hybrid Asymmetric Residual Policy
(SHARP), a model-agnostic framework for improving pre-trained visuomotor
imitation policies in high-precision surgical manipulation tasks. SHARP
decomposes learning into three stages: base policy pretraining, offline
residual data generation, and online residual policy refinement. By learning
bounded residual corrections on top of the base action, SHARP restores
high-frequency closed-loop reactivity to policies that otherwise rely solely on
open-loop action chunks.

The framework is built on three main components. First, an asymmetric
actor-critic architecture allows the critic to exploit privileged simulation
states during training, while the deployed actor remains conditioned only on
visual and proprioceptive observations. This design improves value estimation
under partial observability without introducing additional sensing
requirements at inference time. Second, retrieval-guided residual
supervision combines $k$-nearest-neighbor matching with a value-based
$Q$-filter, allowing the policy to exploit local corrective priors from
successful demonstrations while avoiding excessive dependence on static
offline data. Third, a progressive exploration schedule, together with
hybrid offline-online sampling, provides a smooth transition from imitation
to reinforcement-based refinement and helps maintain useful learning signals
under sparse rewards.

Experiments on diverse image-based surgical manipulation tasks in SurRoL
show that SHARP consistently outperforms non-residual policies and residual
reinforcement learning baselines. It achieves success rates above $90\%$ on
standard tasks and approximately doubles the success rate of the strongest
competing baseline on challenging bimanual tasks, while producing smoother
and more efficient trajectories. We also executed policy-inferred trajectories
on a physical robot across seven tasks with simulation-matched initial setups.
Future work will evaluate online physical deployment and reduce reliance on
privileged training-time state information.

\raggedbottom
\bibliographystyle{IEEEtran}
\bibliography{reference}
\appendix[Additional Implementation and Experimental Details]
\setlength{\textfloatsep}{12pt plus 2pt minus 2pt}
\setlength{\dbltextfloatsep}{12pt plus 2pt minus 2pt}
\input{appendix}

\FloatBarrier
\end{document}

%% file: appendix.tex
\subsection{Additional Framework Illustrations}
\begin{figure*}[!t]
  \centering
  \includegraphics[width=0.9\linewidth]{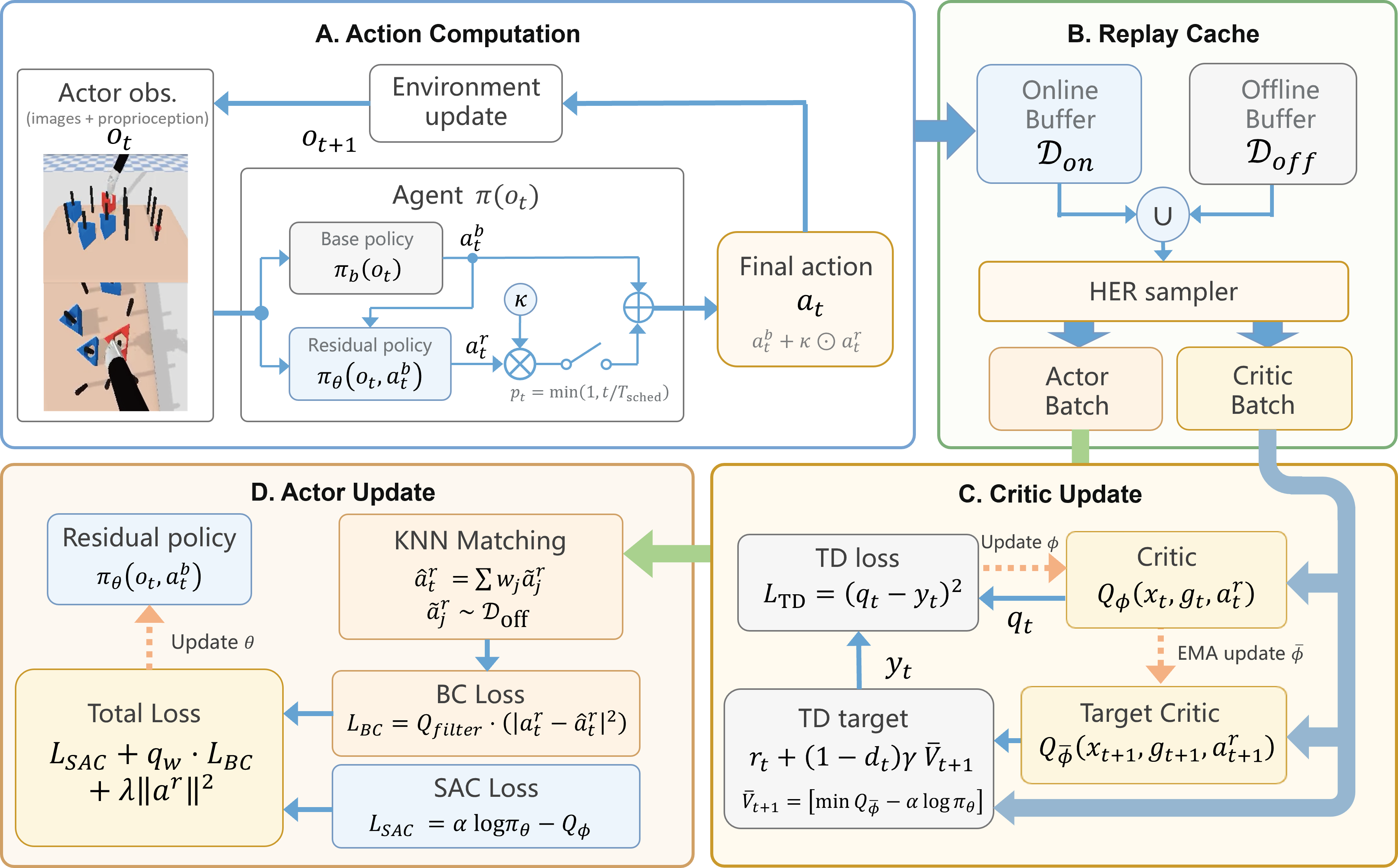}
\caption{Workflow of the residual policy learning stage.
    (a) \textbf{Action Computation:} The residual policy $\pi_{\theta}$ generates a corrective action $a^r_t$ based on actor observations $o_t$ and the base action $a^b_t$ from the frozen base policy $\pi_b$. A probability gate with schedule $p_t=\min(1,t/T_s)$ controls the use of residual corrections, and the final action $a_t$ is a scaled combination of the base and residual actions for environment interaction.
    (b) \textbf{Replay Cache:} Online rollouts are stored in $\mathcal{D}_{\mathrm{on}}$, while demonstration data are retained in $\mathcal{D}_{\mathrm{off}}$. A HER sampler draws from both buffers to construct separate actor and critic batches.
    (c) \textbf{Critic Update:} The critic ensemble $Q_{\phi}$ is updated using privileged information (state $x_t$, goal $g_t$) from the critic batch. TD targets are computed with a target Q-ensemble $Q_{\bar{\phi}}$, which is updated using exponential moving average.
    (d) \textbf{Actor Update:} The residual actor is optimized via a composite loss function that combines a standard SAC objective with a k-nearest-neighbor (kNN)-guided regression loss. Residual actions retrieved from the offline buffer provide reference corrections that are selectively imitated via a value-based filter $Q_{\mathrm{filter}}$, while an action regularization term constrains the magnitude of the residual action.}
  \label{fig::workflow_residual}
\end{figure*}

Figure~\ref{fig::workflow_residual} details the residual policy learning workflow.

\subsection{Base-Policy Implementation Details}
\label{supp:base_details}
\noindent \textbf{Action Chunking Transformer (ACT)} \cite{zhaoLearningFinegrainedBimanual2023a} employs a Conditional Variational Autoencoder (CVAE) architecture \cite{sohnLearningStructuredOutput2015} built upon a Transformer backbone. During training, a CVAE encoder compresses the ground-truth action sequence and current observations into a latent style variable $z$, optimizing the Evidence Lower Bound (ELBO) which comprises a reconstruction loss and a KL-divergence regularization term:
\begin{equation}
\begin{aligned}
\mathcal{L} ={}& -\mathbb{E}_{z \sim q_\phi}[\log p_\theta(\mathbf{a}_t | o_t, z)] \\
&+ \beta D_{\text{KL}}(q_\phi(z | \mathbf{a}_t, o_t) \| p(z))
\end{aligned}
\end{equation}
During inference, the decoder conditions on the current observation and a deterministic prior mean of $z$ to predict a unified action chunk $\mathbf{a}_t = [a_t, \dots, a_{t+H}]$. Unlike the original implementation which aggregates predictions via temporal ensembling, we employ a simplified receding horizon control strategy: at each time step $t$, the policy predicts a full chunk of length $H$, but only the first $T_{\text{exec}}$ actions are executed before the policy is queried again. This allows the model to capture long-horizon dependencies while maintaining computational efficiency.

\noindent \textbf{Diffusion Policy} \cite{chiDiffusionPolicyVisuomotor2024} reformulates robotic manipulation as a conditional generative modeling problem using Denoising Diffusion Probabilistic Models (DDPM) \cite{hoDenoisingDiffusionProbabilistic2020}. Instead of directly regressing an action, the model learns the gradient of the data distribution log-likelihood. The generation process begins with a Gaussian noise vector $x_K \sim \mathcal{N}(0, I)$ and iteratively refines it into a noiseless action sequence $x_0$ through $K$ steps of a learnable denoising process conditioned on visual observations. The network, typically a U-Net \cite{ronnebergerUNetConvolutionalNetworks2015} or Transformer \cite{vaswaniAttentionAllYou2023}, is trained to predict the noise $\epsilon$ added to the clean action signal using the objective:
\begin{equation}
\mathcal{L} = \|\epsilon - \epsilon_\theta(x_k, k, o_t)\|^2
\end{equation}
This iterative stochastic sampling enables the policy to represent complex, multi-modal action distributions, preventing the "averaging" artifacts common in deterministic regression when facing ambiguous states.

$\boldsymbol{\pi_0}$ \cite{black$p_0$VisionlanguageactionFlow2024} represents a class of flow-matching-based Vision-Language-Action (VLA) models that generalize diffusion processes into continuous-time dynamics. Unlike DDPMs which approximate a Stochastic Differential Equation (SDE), $\pi_0$ utilizes Conditional Flow Matching (CFM)~\cite{tong2023improving} to model an Ordinary Differential Equation (ODE) that probabilistically transports a simple prior distribution to the complex action distribution. The model is trained to regress a time-dependent vector field $v_t(x)$ (velocity field) that guides the probability flow:
\begin{equation}
\begin{aligned}
\mathcal{L}_{\text{CFM}} ={}& \mathbb{E}_{t \sim [0,1], \mathbf{a}_0, \mathbf{a}_1} \\
&\left[ \| v_\theta(\mathbf{a}_t, t, o_t) - (\mathbf{a}_1 - \mathbf{a}_0) \|^2 \right]
\end{aligned}
\end{equation}
By enforcing optimal transport paths during training, $\pi_0$ learns straighter generation trajectories compared to the curved paths of diffusion models. This results in a deterministic and numerically stable integration process during inference, allowing for high-fidelity action generation with fewer function evaluations (NFE) while naturally integrating high-dimensional visual and linguistic conditionings.

\subsection{Residual Learning Algorithm}
Algorithm~\ref{alg:residual_asym} summarizes the complete residual-learning procedure.

\begin{algorithm}[!t]
\caption{Asymmetric Residual RL with kNN-guided Actor Update}

\label{alg:residual_asym}
\small
\begin{algorithmic}[1]
\Require Base policy $\pi_b$, residual actor $\pi_\theta$, critic ensemble $Q_\phi$, target critic $Q_{\bar{\phi}}$, temperature $\alpha$, discount factor $\gamma$, residual scale $\kappa$, chunk length $H$, schedule length $T_{\mathrm{sched}}$, online and offline buffer $\mathcal{D}_{\mathrm{on}}$ and $\mathcal{D}_{\mathrm{off}}$, auxiliary weight $q_{\mathrm{w}}$.

\Ensure Residual policy $\pi_\theta(o, a^b)$ and critic $Q_\phi(x,g,a^r)$.
\Ensure Target critic $Q_{\bar{\phi}} \gets Q_\phi$

\State Initialize chunk index $h \gets H$

\For{each environment step $t = 1, 2, \ldots$}
    \State Receive $(o_t, x_t, g_t)$
    \If{$h = H$}
        \State Compute base action chunk: $\mathbf{a}^b_t \gets \pi_b(o_t)$
        \State Reset chunk index: $h \gets 0$
    \EndIf
    \State Select base action: $a^b_t \gets \mathbf{a}^b_t[h]$
    \State Compute probability: $p_t \gets \min(1, t / T_{\mathrm{sched}})$
    \State Sample $u \sim \mathcal{U}(0,1)$
    \State $a^r_t \gets \mathbb{I}[u < p_t] \cdot \pi_\theta(o_t, a^b_t)$
    \State Execute combined action: $a_t \gets a^b_t + \kappa \odot a^r_t$
    \State Observe transition: $(r_t, o_{t+1}, x_{t+1}, g_{t+1}, d_t)$

    \State Store $(o_t, x_t, g_t, a^b_t, a^r_t, r_t, o_{t+1}, x_{t+1}, g_{t+1}, d_t)$ in $\mathcal{D}_{\mathrm{on}}$
    \State Update chunk index: $h \gets h + 1$
\EndFor

\Repeat
    \State Sample mini-batches: $\mathcal{B}_{\mathrm{on}} \sim \mathrm{HER}(\mathcal{D}_{\mathrm{on}})$ and $\mathcal{B}_{\mathrm{off}} \sim \mathcal{D}_{\mathrm{off}}$
    \State Form balanced critic batch: $\mathcal{B} = \mathcal{B}_{\mathrm{on}} \cup \mathcal{B}_{\mathrm{off}}$
    \For{each transition in $\mathcal{B}$}
        \State Obtain the cached next base action $a^b_{t+1}$
        \State Sample next residuals: $a^r_{t+1} \sim \pi_\theta(o_{t+1}, a^b_{t+1})$
        \State $a_{t+1} \gets a^b_{t+1} + \kappa \odot a^r_{t+1}$
        \State  $y_t \gets r_t + (1-d_t)\gamma [\min_i Q_{\bar{\phi}_i}(\cdot) - \alpha \log \pi_\theta(\cdot)]$
    \EndFor
    \State Update critic: $\phi \gets \arg\min_\phi \frac{1}{|\mathcal{B}|}\sum_{t} \left(Q_\phi - y_t\right)^2$
    \State Update target critic: $\bar{\phi} \gets \rho \bar{\phi} + (1-\rho)\phi$

    \State Sample online batch: $\mathcal{B}_{\mathrm{on}} \gets \{(o_t, x_t, g_t, a^b_t)\}$
    \State Sample residuals: $a^r_t \sim \pi_\theta(o_t, a^b_t)$ for $o_t \in \mathcal{B}_{\mathrm{on}}$
    \State Compute combined actions: $a_t \gets a^b_t + \kappa \odot a^r_t$
    \State $L_{\mathrm{SAC}} = \mathbb{E}_{\mathcal{B}_{\mathrm{on}}}\left[\alpha \log \pi_\theta(a^r_t \mid o_t, a^b_t) - Q_\phi(x_t, g_t, a^r_t)\right]$

    \State Sample demos: $\mathcal{B}_{\mathrm{off}} = \{(\tilde{o}^a_j, \tilde{a}^r_j)\} \sim \mathcal{D}_{\mathrm{off}}$
    \For{each $o_t \in \mathcal{B}_{\mathrm{on}}$}
        \State Find $k$ nearest neighbors of $o_t$ in $\{\tilde{o}^a_j\}$
        \State $\hat{a}^r_t \gets \sum_{j \in \mathcal{N}_k(t)} w_{tj} \tilde{a}^r_j$
    \EndFor
    \State $Q_{\mathrm{filter}} = \mathbb{I}\big[Q_{\bar{\phi}}(x_t, g_t, \hat{a}^r_t) \ge Q_{\bar{\phi}}(x_t, g_t, a^r_t)\big]$
    \State $L_{\mathrm{BC}} = \mathbb{E}_{\mathcal{B}_{\mathrm{on}}}\left[Q_{\mathrm{filter}} \cdot \|a^r_t - \hat{a}^r_t\|_2^2 \right]$
    \State $L_{\mathrm{actor}} = L_{\mathrm{SAC}} + q_{\mathrm{w}} \cdot L_{\mathrm{BC}} + \lambda \mathbb{E}\left[\|a^r_t\|_2^2\right]$
    \State Update actor: $\theta \gets \arg\min_\theta L_{\mathrm{actor}}$
    \State Update temperature $\alpha$ via entropy objective
\Until{convergence}

\State \Return Trained residual policy $\pi_\theta$
\end{algorithmic}
\end{algorithm}

\subsection{Baseline Descriptions}
\subsubsection{Residual Baselines}
\label{subsec:residual_baselines}

To evaluate the effectiveness of our proposed SHARP framework, we benchmark against four residual reinforcement learning baselines, ranging from standard implementations to state-of-the-art fine-tuning algorithms. All baselines operate on top of the same pre-trained base policies described in Table \ref{tab:act_hparams}.

\begin{itemize}
    \item \textbf{SAC} \cite{haarnojaSoftActorcriticOffpolicy2018} A standard residual reinforcement learning baseline where the agent learns additive corrections on top of the frozen base policy using the Soft Actor-Critic algorithm. Utilizing an off-policy actor-critic architecture with entropy maximization, this baseline serves as a canonical reference to assess the benefits of other enhancements.

    \item \textbf{SAC\_scaled} A variant of the SAC baseline that incorporates a static action-scale constraint ($\kappa$), By explicitly limiting the magnitude of residual corrections, this method mitigates the risk of destabilizing the base trajectory during early training.

    \item \textbf{Policy Decorator} \cite{yuanPolicyDecoratorModelagnostic2024} A model-agnostic residual policy refinement method that gradually increases the probability of applying residual actions through a progressive exploration schedule. It also employs bounded residual actions to ensure stability.

    \item \textbf{ResFiT} \cite{ankileResidualOffpolicyRL2025} An off-policy residual fine-tuning method designed for high-DoF manipulation. It adopts the \textit{RLPD} \cite{ballEfficientOnlineReinforcement2023} paradigm, which accelerates training by incorporating LayerNorm in the critic network to mitigate Q-value overestimation, and maintaining a replay buffer that mixes $50\%$ online data with $50\%$ offline expert demonstrations during policy update.

    \item \textbf{ResFiT\_scheduled} An augmented version of the ResFiT baseline where the \textit{progressive exploration schedule} is incorporated. In the original ResFiT, the residual policy is active immediately from the start of training. By adding the schedule, we evaluate whether gradually introducing the residual correction (gated by ascending probability $p_t$) can further stabilize the aggressive updates characteristic of RLPD-based methods in surgical manipulation domains.
\end{itemize}

\subsubsection{Non-Residual Baselines}
\label{subsec:non_residual_baselines}

To demonstrate the necessity of the residual architecture for high-fidelity surgical manipulation, we compare our approach against three strong baselines that attempt to solve the task directly without an explicit base-residual decomposition.

\begin{itemize}
    \item \textbf{VINN} \cite{pariSurprisingEffectivenessRepresentation2021} A non-parametric imitation learning baseline that does not require training a policy network. At inference time, VINN retrieves the $k$-nearest neighbors from the offline demonstration dataset based on the similarity of visual embeddings and computes the action via a locally weighted average. This baseline evaluates whether a pure retrieval-based approach is sufficient for high-precision surgical tasks.

    \item \textbf{DEX} \cite{huangDemonstrationguidedReinforcementLearning2023} A reinforcement learning algorithm that effectively guides exploration by modifying the actor-critic objective to penalize deviations from expert behaviors. Uniquely, it employs non-parametric kernel regression to estimate expert actions even at states not explicitly covered in the demonstration data. This algorithm exhibits state-of-the-art performance in state-based surgical tasks, and the experiment tests its effectiveness under image-based scenarios.

    \item \textbf{RLPD} \cite{ballEfficientOnlineReinforcement2023} The underlying off-policy RL algorithm used within the ResFiT baseline, but applied here to learn a full policy $\pi_\theta(a_t|o_t)$ from scratch rather than a residual correction. RLPD utilizes the same critic LayerNorm and $50\%-50\%$ online-offline replay buffer sampling strategy described in Sec.~\ref{subsec:residual_baselines}. This baseline serves as an ablation to verify whether a sample-efficient RL algorithm alone can solve these high-precision tasks given the same amount of expert data.
\end{itemize}

\subsection{Additional Learning Curves and Trajectory Visualizations}
\begin{figure}[H]
  \centering
  \includegraphics[width=\linewidth]{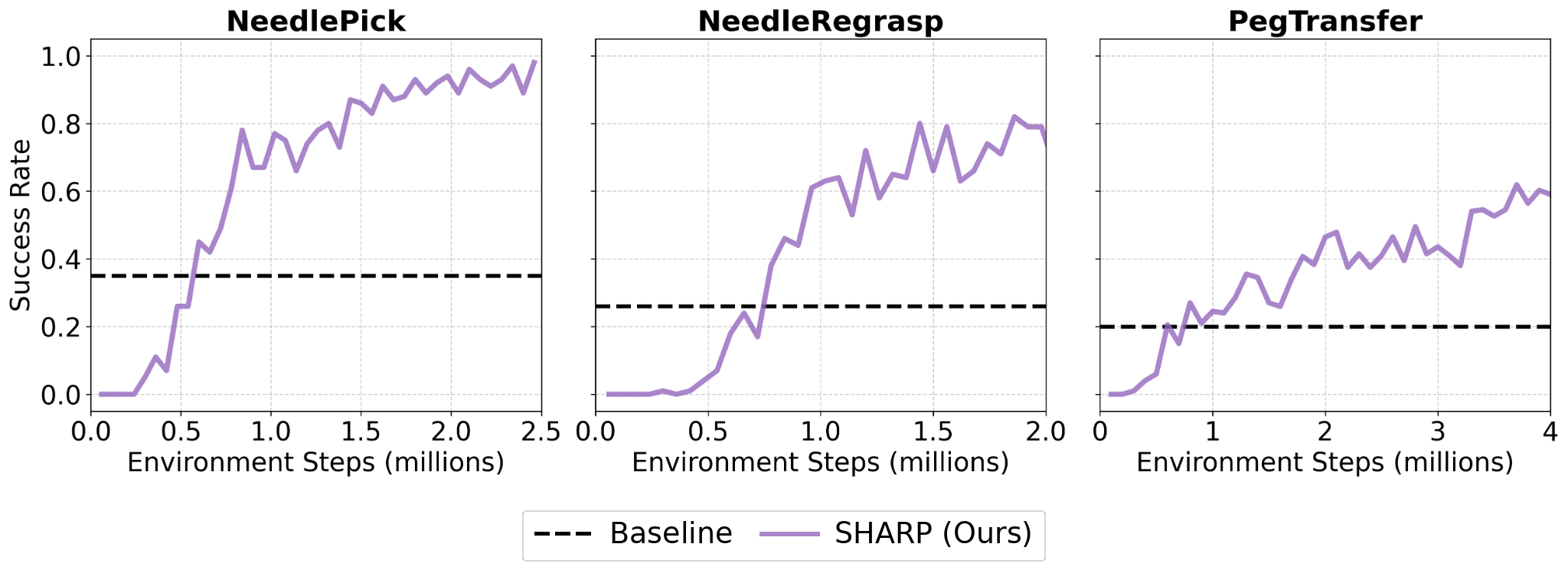}
  \caption{Learning curves on three surgical manipulation tasks
    (NeedlePick, NeedleRegrasp, and PegTransfer), each in a separate panel,
    demonstrating that SHARP transfers to a different base policy without
    architecture-specific modification. The frozen base policy is
    Diffusion Policy (DP), while axes and evaluation protocol
    follow Fig.~\ref{fig::learning_curves_ACT} in the main text: the $x$-axis is online environment
    interaction steps (in millions) and the $y$-axis is task success rate,
    evaluated over 100 episodes every 100k steps under domain
    randomization. The horizontal black dashed line (``Baseline'') marks
    the success rate of pure DP policy; the purple curve
    (``Ours'') is SHARP applied on top of it.}
  \label{fig::learning_curves_DP}
\end{figure}

\begin{figure}[H]
  \centering
  \includegraphics[width=\linewidth]{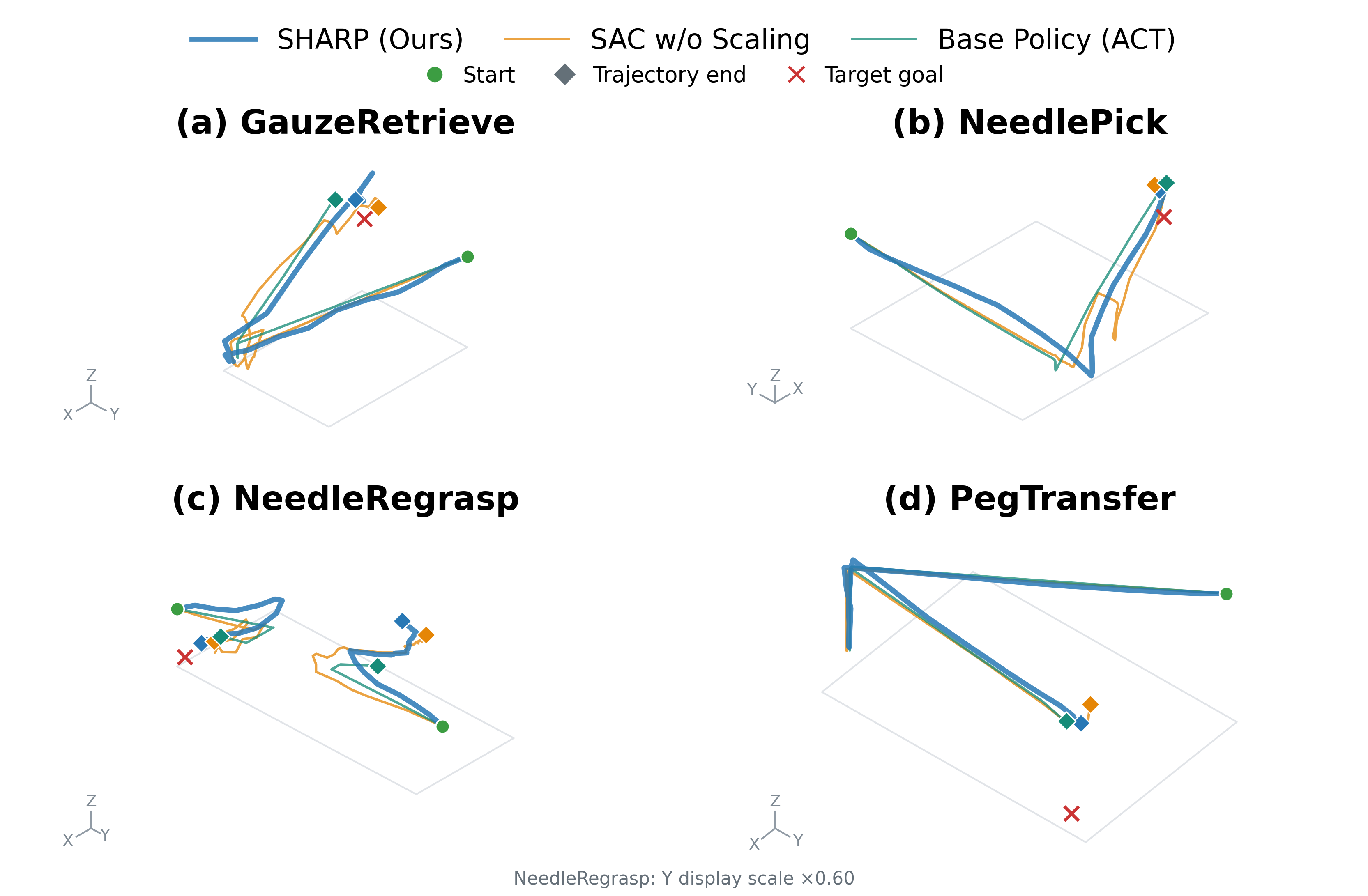}
  \caption{Visualization of end-effector trajectories in the SurRoL simulation environment across four tasks: GauzeRetrieve, NeedlePick, NeedleRegrasp, and PegTransfer. The plots compare the performance of three policies under identical initializations: our method SHARP (blue), SAC without scaling (orange), and the Base Policy ACT (green). Green dots indicate the starting positions, and red crosses denote the target goal positions. As illustrated, SHARP generates significantly smoother and more direct trajectories compared to the baselines, particularly SAC, which exhibits notable jitter and instability.}
  \label{fig:trajectories}
\end{figure}

Additional learning curves and trajectory visualizations are provided in Figs.~\ref{fig::learning_curves_DP} and~\ref{fig:trajectories}.

\subsection{Implementation Details}
\label{sec:appendix}
This appendix provides implementation details to support reproducibility and comparison. It includes the core hyperparameters for SHARP (Table~\ref{tab:res_surgical_bipeg_hparams}), settings for ACT, Diffusion Policy, and $\pi_0$ (Tables~\ref{tab:act_hparams}, \ref{tab:diffusion_hparams}, and~\ref{tab:pi0_hparams}), auxiliary loss weights (Table~\ref{tab:aux_weight_tasks}), and the task/action/observation specifications used in our SurRoL evaluations (Table~\ref{tab:task_specs}).

\begin{table}[H]
\footnotesize
\vspace{0pt}
\centering
\caption{Core hyperparameters for the SHARP agent.}
\label{tab:res_surgical_bipeg_hparams}

\setlength{\tabcolsep}{4pt}

\begin{tabular}{lc}
\toprule
Parameter & Value \\
\midrule
Learning starts & $1\text{e}3$ \\
Replay buffer capacity & $3\text{e}6$ \\
Batch size & $1024$ \\
Progressive exploration length $T_{\mathrm{sched}}$ & $1\text{e}6$ \\
Number of demo trajectories & $100$ \\

Discount factor $\gamma$ & $0.99$ \\
Reward scale & $1.0$ \\

Actor learning rate & $1\text{e}{-4}$ \\
Critic learning rate & $1\text{e}{-4}$ \\
Temperature learning rate & $1\text{e}{-4}$ \\
Initial temperature $\alpha_0$ & $0.1$ \\

Soft target update $\tau$ & $5\text{e}{-3}$ \\
Update epochs per iteration & $40$ \\
Number of nearest neighbors $k$ & $1$ \\
Hidden layer size & $256$ \\
Number of hidden layers & $3$ \\
Hidden activation & ReLU \\
Last layer activation & Linear \\
\bottomrule
\end{tabular}
\end{table}
\begin{table*}[!t]
\footnotesize
\caption{Task Definitions and Network Dimensions for Residual Policy Learning}
\label{tab:task_specs}
\centering
\renewcommand{\arraystretch}{1.3}

\begin{tabularx}{\textwidth}{l X p{1.9cm} p{3.8cm} p{3.5cm}}
\toprule
\textbf{Task} &
\textbf{Task Description} &
\textbf{Action Space} &
\textbf{Critic Input} &
\textbf{Actor Input} \\
\midrule

\multicolumn{5}{c}{\textit{\textbf{Single-Arm Manipulation Tasks}}} \\
\midrule

NeedleReach &
Move the jaw tip to the target needle location. The needle position and orientation are randomly generated within workspace limits. &

\multirow{15}{=}{\textbf{5D}:\\ $\Delta$Pos (3)\\ $\Delta$Ori (1)\\ Grip (1)} &
\multirow{3}{=}{\textbf{15D}: EE Pose (6), Grip (1), Goal (3), Base-policy Action (5)} &
\multirow{15}{=}{\textbf{1036D}:\\ Visual embeddings from one base and one wrist cameras ($512{\times}2$)\\ EE Pose (6), Grip (1)\\ Base-policy Action (5)} \\

\cmidrule{1-2} \cmidrule{4-4}

NeedlePick &
Pick the needle and move it to the target location. The needle is randomly generated within workspace limits. &
&
\multirow{12}{=}{\textbf{27D}: EE Pose (6), Grip (1), Obj Pos (3), Rel Pos (3), Waypoint (6), Goal (3), Base-policy Action (5)} &
\\

\cmidrule{1-2}

GauzeRetrieve &
Retrieve the suture gauze and place it at the target location. Gauze pose is randomized within the workspace. &
& & \\

\cmidrule{1-2}

PegTransfer &
Transfer the red block to the target peg. Initial block poses and target peg locations are shuffled. &
& & \\

\cmidrule{1-2}

MatchBoard &
Pick up a digit or alphabet block and place it into the corresponding groove. Object identity and initial pose are randomized. &
& & \\

\midrule
\multicolumn{5}{c}{\textit{\textbf{Dual-Arm Manipulation Tasks}}} \\
\midrule

NeedleRegrasp &
Handover the needle between two arms. Needle pose, target orientations, and inter-arm spatial configurations are randomized. &
\multirow{6}{=}{\textbf{10D}:\\ $\Delta$Pos ($3{\times}2$)\\ $\Delta$Ori ($1{\times}2$)\\ Grip ($1{\times}2$)} &
\multirow{6}{=}{\textbf{48D}: EE Poses ($6{\times}2$), Grips ($1{\times}2$), Obj Pos (3), Rel Poses ($3{\times}2$), Waypoints ($6{\times}2$), Goal (3), Base-policy Action (10)} &
\multirow{6}{=}{\textbf{1560D}:\\ Visual embeddings from one base and two wrist cameras ($512{\times}3$)\\ EE Poses ($6{\times}2$), Grips ($1{\times}2$)\\ Base-policy Action (10)} \\

\cmidrule{1-2}

BiPegTransfer &
Use both arms to transfer the red block to the target peg. Block pose and target placement are randomized. &
& & \\

\bottomrule
\multicolumn{5}{p{0.96\textwidth}}{\footnotesize \textit{Note:} Abbreviations used: EE = End-Effector; Pos = Position; Ori = Orientation; Rel = Relative; Obj = Task Object (Needle/Gauze/Block).}
\end{tabularx}
\end{table*}
\begin{table}[H]
\footnotesize
\vspace{0pt}
\centering
\caption{Key hyperparameters for the ACT base policy.}
\label{tab:act_hparams}
\setlength{\tabcolsep}{4pt}

\begin{tabular}{lc}
\toprule
Parameter & Value \\
\midrule
Gradient steps & $1\text{e}{5}$ \\
Observation horizon & $1$ \\
Action horizon & $8$ \\
Prediction horizon & $16$ \\
Batch size & $64$ \\
Optimizer & AdamW \\
Learning rate & $1\text{e}{-5}$ \\
Optimizer weight decay & $1\text{e}{-4}$ \\
Vision backbone & ResNet-18 (ImageNet1K) \\
Dropout & $0.1$ \\
Feedforward dimension & $3200$ \\
Feedforward activation & ReLU \\
Encoder layers & $4$ \\
Decoder layers & $1$ \\
Attention heads & $8$ \\
Hidden dimension & $512$ \\
KL weight & $10.0$ \\
VAE latent dimension & $32$ \\
VAE encoder layers & $4$ \\
\bottomrule
\end{tabular}
\end{table}
\begin{table}[H]
\footnotesize
\vspace{0pt}
\centering
\caption{Key hyperparameters for the DP base policy.}
\label{tab:diffusion_hparams}
\setlength{\tabcolsep}{4pt}
\begin{tabular}{lc}
\toprule
Parameter & Value \\
\midrule
Gradient steps & $1\text{e}{5}$ \\
Observation horizon & $1$ \\
Action horizon & $4$ \\
Prediction horizon & $8$ \\
Batch size & $64$ \\
Optimizer & Adam \\
Learning rate & $1\text{e}{-4}$ \\
Optimizer weight decay & $1\text{e}{-6}$ \\
Vision backbone & ResNet-18 \\
Crop shape & $200 \times 200$ \\
Use group norm & Yes \\
UNet downsampling dimension & $(512,\; 1024,\; 2048)$ \\
UNet kernel size & $5$ \\
UNet groups & $8$ \\
Diffusion step embedding dimension & $128$ \\
Prediction type & epsilon \\
Noise scheduler & DDPM \\
Train diffusion steps & $100$ \\
Beta start & $0.0001$ \\
Beta end & $0.02$ \\
Clip sample & Yes \\
Clip range & $1.0$ \\
\bottomrule
\end{tabular}
\end{table}
\begin{table}[H]
\footnotesize
\vspace{0pt}
\centering
\caption{Key hyperparameters for the $\pi_0$ base policy.}
\label{tab:pi0_hparams}
\setlength{\tabcolsep}{4pt}

\begin{tabular}{lc}
\toprule
Parameter & Value \\
\midrule
Gradient steps & $2\text{e}{5}$ \\
Observation horizon & $1$ \\
Action horizon & $10$ \\
Prediction horizon & $15$ \\
Batch size & $32$ \\
Paligemma variant & gemma\_2b\_lora \\
Action expert variant & gemma\_300m\_lora \\
Max action dimension & $32$ \\
Max state dimension & $32$ \\
Optimizer & AdamW \\
Learning rate & $2.5\text{e}{-5}$ \\
Optimizer betas & $(0.9, 0.95)$ \\
Optimizer weight decay & $1\text{e}{-10}$ \\
Freeze vision encoder & True \\
Train expert only & False \\
Train state projector & True \\
Projector width & $1024$ \\
\bottomrule
\end{tabular}
\end{table}
\begin{table}[H]
\footnotesize
\centering
\caption{Auxiliary loss weight across different ACT-based tasks.}
\label{tab:aux_weight_tasks}
\setlength{\tabcolsep}{4pt}

\begin{tabular}{lc}
\toprule
Task & Aux weight \\
\midrule
NeedlePick & $5$ \\
NeedleRegrasp & $5$ \\
GauzeRetrieve & $5$ \\
PegTransfer & $10$ \\
BiPegTransfer & $20$ \\
MatchBoard & $20$ \\
\bottomrule
\end{tabular}
\end{table}